\pdfoutput=1
\documentclass[letterpaper]{article} 
\usepackage{aaai2027}  

\usepackage[hyphens]{url}  
\usepackage{graphicx} 
\graphicspath{{Figures/}{./}}
\usepackage{natbib}  
\usepackage{caption} 
\usepackage{algorithm}
\usepackage{algorithmic}
\usepackage{amsmath}
\usepackage{amssymb}
\usepackage{amsthm}

\theoremstyle{plain}
\newtheorem{theorem}{Theorem}
\newtheorem{proposition}{Proposition}

\theoremstyle{definition}

\usepackage{booktabs}
\usepackage{multirow}
\usepackage{colortbl}

\title{Recovering Predictions without Regretting Decisions:\\
A Cone-Constrained Prediction Recovery for Decision-Focused Learning}
\author{
    Junhyeong Lee\textsuperscript{1}\equalcontrib,
    Sangjin Jin\textsuperscript{1}\equalcontrib,
    Yongjae Lee\textsuperscript{1,2}\corresponding
}
\affiliations{
    \textsuperscript{1}UNIST, Ulsan, Republic of Korea\quad\textsuperscript{2}LinqAlpha, New York, NY, USA\\
    \{jun.lee, sj.jin, yongjaelee\}@unist.ac.kr
}

\newcommand{\rev}[1]{#1}
\definecolor{sdgray}{gray}{0.40}
\begin{document}

\maketitle

\begin{abstract}
Decision-Focused Learning (DFL) often improves decision quality at the expense of prediction accuracy, a phenomenon commonly interpreted as an inherent trade-off. We challenge this interpretation. Exact regret depends on a prediction only through its induced decision, leaving the prediction unidentified within the corresponding decision-equivalence region. Consequently, poor prediction accuracy can reflect unclaimed degrees of freedom rather than a necessary cost of decision quality. Simply adding prediction error to the training objective does not isolate this freedom, because it can also change which decision region is selected. Motivated by this observation, we propose Cone-constrained Prediction Recovery (CPR), a post-hoc recovery method that refines a trained predictor within anchored convex subsets of the optimality cones of its base decisions. CPR jointly corrects the predictor's affine mapping through a convex quadratic program. The base predictor is always feasible, guaranteeing that prediction error cannot increase; for linear optimization with unique base solutions and strict anchoring, CPR preserves the returned decisions and regret on the correction instances. Across five DFL methods on standard DFL benchmarks and a real-world problem, CPR substantially reduces prediction error while leaving regret nearly unchanged, without retraining or access to the original training procedure.
\end{abstract}

\begin{links}
    \link{\rev{Code}}{https://github.com/FinJun/CPR}
\end{links}

\section{Introduction}
\label{sec:intro}

Many decisions must be made before their underlying parameters are known. The predict-then-optimize pipeline predicts those parameters from contextual data and then solves the optimization problem using the predictions, with the predictor trained under a standard prediction loss that ignores the downstream problem. Errors of similar magnitude can affect the downstream objective very differently, so prediction accuracy is not aligned with decision quality. Decision-Focused Learning (DFL) instead trains the predictor for decision quality~\cite{donti2017task,wilder2019melding,elmachtoub2022smart}, measured by regret, the gap between the decision induced by the predicted parameters and the full-information optimum, both evaluated under the true parameters.

Despite improving decision quality, DFL frequently produces less accurate predictions than prediction-focused training~\cite{wilder2019melding,mandi2020interior,mandi2022decision,pan2024bpqp}. Prior work has addressed this empirical trade-off by adding a prediction loss to the decision-focused loss~\cite{ferber2020mipaal,mandi2022decision,shah2022decision,pan2024bpqp}, where the weighting coefficient selects an operating point between prediction error and regret. This treats the two quantities as competing objectives and assumes that reducing regret generally requires accepting some degradation in prediction accuracy.

These observations motivate our question. \emph{Must prediction accuracy be sacrificed to achieve low regret?} The two objectives are not in conflict for a prediction, since the true cost attains zero prediction error and zero regret at once. The difficulty is identification. A nonzero cost with a unique optimizer can be scaled arbitrarily without changing that decision or its regret. Regret can therefore leave arbitrarily large prediction error undetermined. This is consistent with the characterization of the regret gradient as the decision-relevant component of the prediction error gradient~\cite{lee2026pear}, under which DFL does not move against prediction accuracy but carries no signal about components that do not change decisions for the current downstream problem. \rev{Such components are harmless while the downstream problem stays fixed, but they can alter decisions once it changes after deployment, which is a practical reason to recover prediction accuracy after training.}

Decision-preserving directions for reducing prediction error therefore exist in the prediction space, but training cannot access them directly, since a single parameter update moves every instance and output dimension at once and so couples decision-relevant and decision-irrelevant errors. Reducing the latter during training can perturb the predictions that determine decision quality, producing an apparent conflict even where none exists at the level of individual predictions.

To address this coupling, we propose \textbf{CPR} (\textbf{C}one-constrained \textbf{P}rediction \textbf{R}ecovery), a correction for trained predictors with an affine prediction head. \textsc{CPR} minimizes prediction error under optimality-cone constraints that keep base solutions optimal. With unique base solutions and strict anchoring, they also preserve returned decisions and regret exactly. For discrete problems, relaxation geometry preserves decision quality empirically. It fixes the representation, requires no base loss or gradients, and applies to any predictor.

\noindent\textbf{Our contributions are as follows:}
\begin{itemize}
    \item \textbf{Prediction recoverability.} We characterize the prediction error removable without changing decision quality and how shared parameters create the apparent trade-off.

    \item \textbf{Decision-preserving prediction correction.} CPR recovers prediction accuracy with one convex program, without revisiting the base training procedure.

    \item \textbf{Strong empirical performance.} Across synthetic and real-world benchmarks, CPR substantially reduces prediction error with little change in regret. Applying CPR to a model trained on the original problem also attains strong regret under a changed optimization problem, with no retraining.
\end{itemize}

\section{Related Work}
\label{sec:related}

\paragraph{Decision-Focused Learning.}
Decision-Focused Learning trains predictors for the quality of the decisions they induce, and the difficulty is extracting a learning signal aligned with regret. One line of work embeds the problem as a differentiable layer and implicitly differentiates an optimality condition of the solver~\rev{\cite{amos2017optnet, agrawal2019differentiable, agrawal2019differentiating, butler2023efficient, pan2024bpqp, magoon2025differentiation}}. Others design surrogate losses~\rev{\cite{elmachtoub2022smart, mulamba2021contrastive, mandi2022decision, berden2025solver}} or estimate gradients from how decisions change under perturbations~\rev{\cite{berthet2020learning, vlastelica2020differentiation, niepert2021implicit}}. Recent work characterizes the regret gradient as a tangent-space projection of the prediction error gradient~\cite{lee2026pear}, so the filtered components carry no regret signal and DFL leaves them uncorrected rather than actively opposing accuracy. Prior work instead combines prediction and decision-focused losses in a hybrid training objective~\cite{ferber2020mipaal, mandi2022decision, shah2022decision, pan2024bpqp}. CPR treats the residual prediction error left by DFL as a constrained correction problem after training and minimizes it under cone constraints that preserve the downstream decisions of a trained model on the correction instances, without updating the representation.

\paragraph{Parametric Optimization.}
Parametric optimization studies how optimal solutions vary with problem data~\cite{bonnans2013perturbation}. Treating objective coefficients as parameters partitions that space into polyhedral regions on which a given solution stays optimal~\cite{gal1972multiparametric, borrelli2003geometric}. For a fixed polytope these are the normal cones of its faces~\cite{rockafellar1998variational}, and a vector in the relative interior of a vertex cone selects that vertex uniquely~\cite{ziegler2012lectures}. These regions also arise in inverse optimization, which infers objective parameters from observed decisions by requiring the observations to be optimal~\cite{chan2025inverse,tavasliouglu2018structure}. Since one decision is consistent with many objective vectors, classical formulations select the one closest to an initial estimate~\cite{ahuja2001inverse}. CaVE aligns predicted coefficients with the normal cone of the ground-truth decision during training~\cite{tang2024cave}, whereas CPR uses the cones of a trained predictor's own decisions to constrain prediction correction after training.

\section{Preliminaries}
\label{sec:preliminaries}
\paragraph{Predict-then-Optimize.}
Given a cost vector $c\in\mathbb R^m$, consider the linear optimization problem
\begin{equation}
\begin{aligned}
\mathcal Z^\star(c)=\arg\min_{z\in\mathbb R^m}\quad &c^\top z\\
\mathrm{s.t.}\quad &Az=b,\\
&Gz\leq h.
\end{aligned}
\label{eq:pto}
\end{equation}
Here $A\in\mathbb R^{p\times m}$, $b\in\mathbb R^p$, $G\in\mathbb R^{q\times m}$, and $h\in\mathbb R^q$ define the constraints, with variable bounds absorbed into $Gz\leq h$. The constraints are known at decision time, and we assume throughout that the feasible region $\mathcal Z$ is a nonempty compact polytope, so an optimizer exists and $\mathcal Z$ has finite diameter. We write $\mathcal Z^\star(c)$ for the set of optimal solutions and $z^\star(c)\in\mathcal Z^\star(c)$ for the decision returned.
\paragraph{Prediction and Regret.}
Let $(x,c)\sim\mathbb P$, where $x\in\mathcal X$ is the observed context and $c\in\mathbb R^m$ is the unknown true cost vector. A predictive model $f_\theta:\mathcal X\rightarrow\mathbb R^m$ gives the prediction $\hat c_\theta(x)=f_\theta(x)$, and substituting it for the unknown cost in Eq.~\eqref{eq:pto} gives the decision $\hat z_\theta(x)=z^\star(\hat c_\theta(x))$. Prediction accuracy is measured by the squared loss $\ell_{\mathrm{pred}}(\hat c,c)=\frac12\|\hat c-c\|_2^2$ and decision quality by the exact regret
\begin{equation}
\mathcal R(\hat c;c)=c^\top z^\star(\hat c)-c^\top z^\star(c).
\label{eq:regret}
\end{equation}
The first term evaluates the induced decision under the true cost and the second is the full-information optimum. Prediction-focused learning minimizes the expected prediction loss, whereas DFL targets the expected regret. We write $f_{\theta_0}$ for an arbitrary pretrained predictor.

\paragraph{Optimality Cones.}
For $\bar z\in\mathcal Z$, its optimality cone is the set of cost vectors under which $\bar z$ is optimal:
\begin{equation}
\begin{aligned}
\mathcal K(\bar z)
&=\left\{c\in\mathbb R^m\colon\bar z\in\mathcal Z^\star(c)\right\}\\
&=\left\{c\in\mathbb R^m\colon c^\top(z-\bar z)\geq0,\ \forall z\in\mathcal Z\right\}.
\end{aligned}
\label{eq:optimality-cone}
\end{equation}
The cone is convex and polyhedral, being the negative of the normal cone of $\mathcal Z$ at $\bar z$~\cite{rockafellar1998variational}, and the second representation follows from the optimality condition $c^\top\bar z\leq c^\top z$ for all $z\in\mathcal Z$. A boundary vector may admit several optima, in which case the solver need not return $\bar z$, while for a vertex $\bar z$ any $c\in\operatorname{ri}\mathcal K(\bar z)$ makes it the unique optimum~\cite{ziegler2012lectures}.

\section{Prediction Recoverability}
\label{sec:recoverability}

\subsection{Decision Equivalence and Underidentification}
\label{subsec:underidentification}

Exact regret evaluates a prediction only through the decision it induces, so predictions that produce the same decision $\bar z$ have the same regret for every true cost, however different their errors. This ambiguity is captured by the decision-equivalence set $\mathcal E(\bar z)=\{\tilde c\in\mathbb R^m\colon z^\star(\tilde c)=\bar z\}$. If $\bar z$ is uniquely optimal under a nonzero $\tilde c$, it remains so under $a\tilde c$ for every $a>0$. Thus $\mathcal E(\bar z)$ contains an unbounded positive ray with arbitrarily different prediction errors. A surrogate, regularizer, or optimization path may select one member of this set, but exact regret itself does not. For instance $i$, let $\hat c_i^0=f_{\theta_0}(x_i)$, $\bar z_i=z^\star(\hat c_i^0)$, and $\mathcal K_i=\mathcal K(\bar z_i)$, so $\hat c_i^0\in\mathcal K_i$.

\subsection{Instancewise Prediction Recoverability}
\label{subsec:prediction-space}

The closest prediction that preserves the optimality of $\bar z_i$ is
\begin{equation}
c_i^{\mathrm{orc}}
=
\Pi_{\mathcal K_i}(c_i)
=
\arg\min_{\tilde c\in\mathcal K_i}
\frac12\|\tilde c-c_i\|_2^2.
\label{eq:oracle-projection}
\end{equation}

Since $\mathcal K_i$ is closed and convex, the projection is unique. It separates removable error from the error that remains when $\bar z_i$ must stay optimal after correction.
\begin{equation}
M_{0,i}=\tfrac12\|\hat c_i^0-c_i\|_2^2,
\qquad
M_{\mathrm{irr},i}=\tfrac12\operatorname{dist}^2(c_i,\mathcal K_i).
\label{eq:recoverability-components}
\end{equation}
Because $\hat c_i^0\in\mathcal K_i$, the difference $M_{0,i}-M_{\mathrm{irr},i}$ is nonnegative and is the error removable by correcting instance $i$ independently. The irreducible term depends on the base decision rather than the predictor architecture and vanishes exactly when $c_i\in\mathcal K_i$. With $z_i^\star=z^\star(c_i)$ and $D_{\mathcal Z}=\sup_{z,z'\in\mathcal Z}\|z-z'\|_2$, the following result quantifies how a suboptimal decision constrains recoverability.

\begin{proposition}[Regret imposes irreducible error]
\label{prop:regret-irreducible}
For each $i$,
$M_{\mathrm{irr},i}=0$ if and only if
$\mathcal R(\hat c_i^0;c_i)=0$. Otherwise,
\begin{equation}
M_{\mathrm{irr},i}
\geq
\frac{\mathcal R(\hat c_i^0;c_i)^2}
{2\|\bar z_i-z_i^\star\|_2^2}
\geq
\frac{\mathcal R(\hat c_i^0;c_i)^2}
{2D_{\mathcal Z}^2}.
\label{eq:regret-lower-bound}
\end{equation}
\end{proposition}

Averaging over $n$ labeled instances gives $M_0=\frac1n\sum_i M_{0,i}$ and $M_{\mathrm{orc}}=\frac1n\sum_i M_{\mathrm{irr},i}$, so $M_0-M_{\mathrm{orc}}$ is the error removable under independent predictions. That difference is an analytical benchmark, since the oracle assigns a separate output to each instance and may lie on a cone boundary, where the returned optimum is not fixed. Appendix~A.1\ \rev{of the extended version} provides the proof of Proposition~\ref{prop:regret-irreducible}.

\subsection{Recoverability under Shared Parameters}
\label{subsec:parameter-space}

The projections in Eq.~\eqref{eq:oracle-projection} are chosen independently and need not be jointly realizable by one predictor. A shared parameter update changes the predictions across instances simultaneously, so movements toward the instancewise projections can conflict even when each projection is well defined. We consider a predictor class $\mathcal H$ containing $f_{\theta_0}$ and define
\begin{equation}
\begin{aligned}
M_{\mathcal H}
=
\inf_{f\in\mathcal H}\quad
&
\frac{1}{2n}\sum_{i=1}^{n}\|f(x_i)-c_i\|_2^2
\\
\text{\rm s.t.}\quad
&
f(x_i)\in\mathcal K_i,
\qquad i=1,\ldots,n.
\end{aligned}
\label{eq:shared-restricted-error}
\end{equation}

\rev{The instancewise oracle drops the single-predictor requirement, and $f_{\theta_0}$ is feasible for this problem, so}
\begin{equation}
M_{\mathrm{orc}}\leq M_{\mathcal H}\leq M_0.
\label{eq:joint-recoverability}
\end{equation}
The lower bound is attained when one predictor realizes all instancewise projections $c_i^{\mathrm{orc}}$. Otherwise, $M_{\mathcal H}-M_{\mathrm{orc}}$ measures the additional error imposed by the predictor class beyond decision preservation. The gap $M_0-M_{\mathcal H}$ is the largest error reduction attainable within $\mathcal H$ while keeping every base decision optimal. \rev{Since a shared update moves all predictions at once, recovery must be optimized jointly.}

\begin{figure}[t]
    \centering
    \includegraphics[width=\columnwidth]{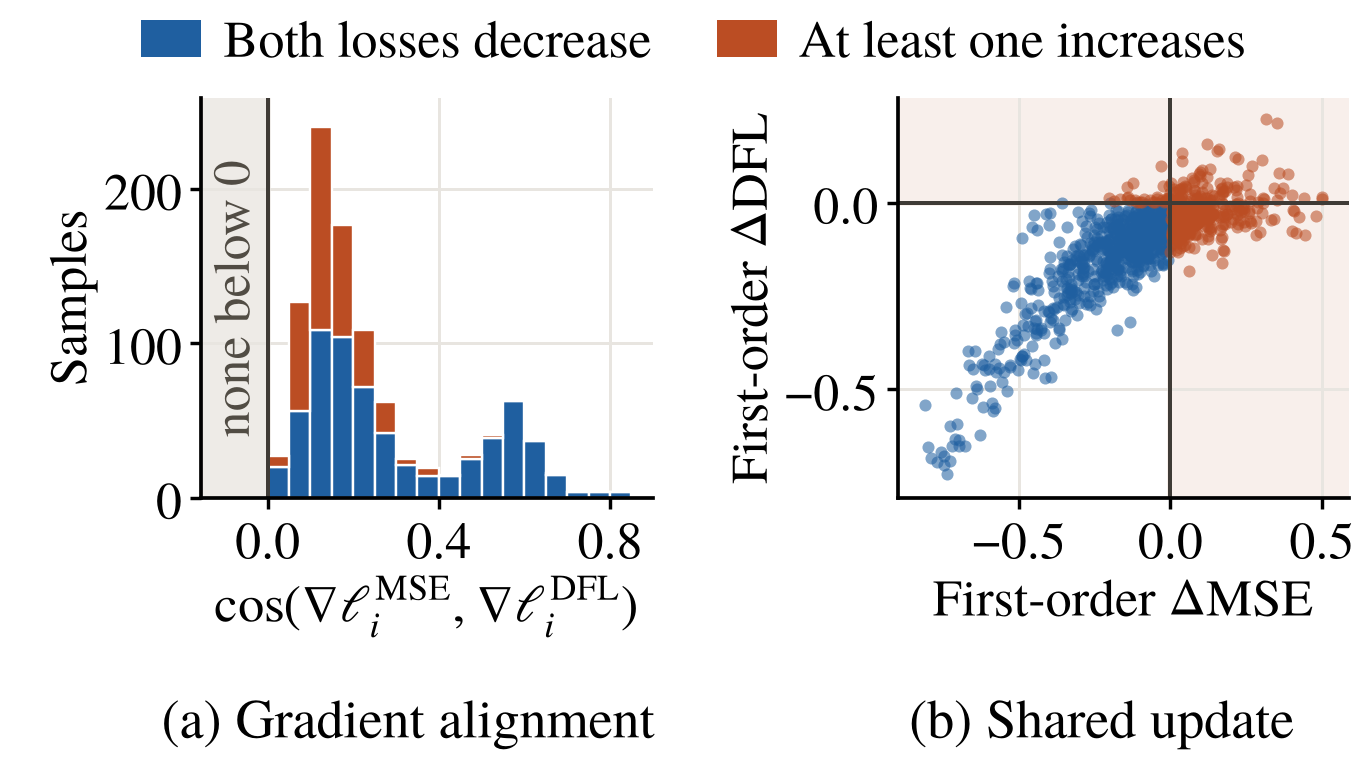}
    \caption{MSE and SPO+ losses on synthetic knapsack. Their per-sample gradients are positively aligned for every sample in (a), yet the shared update fails to decrease both losses for 35.6\% of samples, shown by the shaded region in (b).}
    \label{fig:spo_ks_update}
\end{figure}

\subsection{Why Correction Follows Training}
\label{subsec:training-time}

\begin{figure*}[t!]
    \centering

        \includegraphics[width=\textwidth]{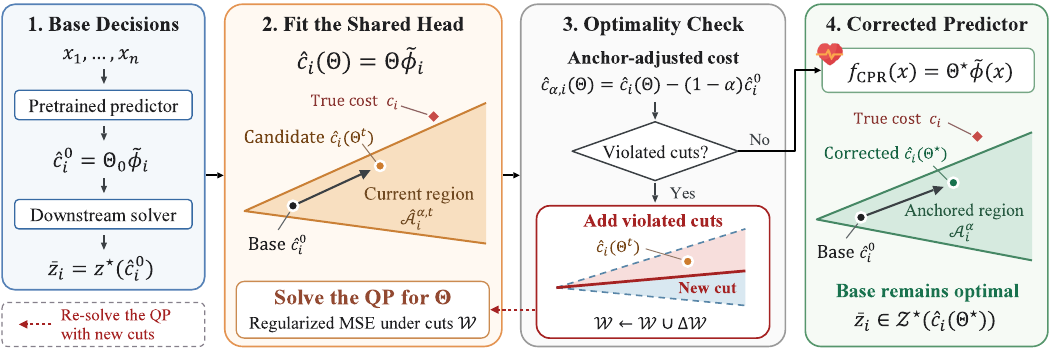}

    \caption{\rev{Overview of Cone-constrained Prediction Recovery (CPR). CPR records the decisions induced by a pretrained predictor and reduces prediction error by updating only the shared prediction head. For each correction instance $i$, the optimality cuts used in round $t$ of Algorithm~\ref{alg:cpr} define the current region $\widehat{\mathcal A}_i^{\alpha,t}$ for the candidate prediction. The corrected prediction lies in the anchored region $\mathcal A_i^\alpha$, where the base decision remains optimal.}}
    \label{fig:cpr_framework}
\end{figure*}

The analysis above requires reference decisions $\bar z_i$ that remain fixed while the predictor changes. During training, using the current decision $z^\star(f_\theta(x_i))$ makes the cone constraint $f_\theta(x_i)\in\mathcal K(z^\star(f_\theta(x_i)))$ automatically true and therefore nonrestrictive. A previous decision can instead be frozen, but training must specify when it is updated, and each update changes the feasible set. CPR avoids this moving-reference problem by fixing the trained predictor and its base decisions before correction.

For $\gamma\geq0$, a hybrid training objective does not provide the same samplewise condition. It minimizes
\begin{equation}
\frac1n\sum_{i=1}^n
\left[
\gamma\,\ell_{\mathrm{pred}}(f_\theta(x_i),c_i)
+
\ell_{\mathrm{dec}}(f_\theta(x_i),c_i)
\right].
\label{eq:scalarized-objective}
\end{equation}
Since it averages over instances, gains on some can offset losses on others. Figure~\ref{fig:spo_ks_update} shows this on a synthetic knapsack task. Although all nonzero instancewise MSE and SPO+ prediction gradients are positively aligned in panel (a), the shared batch direction reduces both batch losses but increases at least one loss for 35.6\% of the instances in panel (b). Alignment therefore does not imply samplewise improvement.

\begin{proposition}[Hybrid objectives give no samplewise guarantee]
\label{prop:hybrid-gap}
\label{prop:scalarization-gap}
For every $\gamma\geq0$, there exist a downstream problem, labeled instances, a base predictor, and an update to its parameters that strictly decreases the empirical hybrid objective in Eq.~\eqref{eq:scalarized-objective}, with $\ell_{\mathrm{dec}}=\mathcal R$, while strictly increasing the regret for at least one instance.
\end{proposition}

Proposition~\ref{prop:hybrid-gap} extends this SPO+ example to exact regret and every $\gamma$. It shows that hybrid scalarization cannot guarantee preservation on each instance even when its aggregate objective improves. It does not rule out constrained training with separately maintained references. \rev{With fixed references, each} base decision contributes a stable cone constraint to the shared update, so improvements on other instances cannot offset its violation. Appendix~A.2 constructs this case using one shared bias update across three instances.

\section{Cone-constrained Prediction Recovery}
\label{sec:cpr}

CPR applies this correction after training, as summarized in Figure~\ref{fig:cpr_framework}. It freezes the representation, records each base decision, and optimizes only an affine prediction layer under anchored optimality constraints. The constraints keep each LP base decision optimal. For an integer problem we use the linear relaxation \rev{of its feasible set}.

\subsection{Correction Model}
\label{subsec:model-parameterization}

Let $\phi_i$ be the fixed representation presented to an affine prediction layer, and let $\tilde\phi_i=[\phi_i^\top,1]^\top$ include an intercept. The base and corrected predictions are
\begin{equation}
\hat c_i^0=\Theta_0\tilde\phi_i,
\qquad
\hat c_i(\Theta)=\Theta\tilde\phi_i,
\label{eq:correction-model}
\end{equation}
Here, $\theta_0$ denotes the pretrained model parameters, while $\Theta_0,\Theta\in\mathbb R^{m\times(d+1)}$ specify the affine prediction layer before and after correction. \rev{CPR does not update the representation. It changes only the final affine layer, from $\Theta_0$ to $\Theta$, and this single $\Theta$ is shared by all correction instances rather than fitting a separate cost vector for each.} For a general pretrained predictor, $f_{\theta_0}(x_i)$ serves as $\phi_i$, and $\Theta_0=[I\ \ 0]$ reproduces its predictions exactly.

\begin{algorithm}[t!]
\caption{CPR with Optimality Cuts}
\label{alg:cpr}
\begin{algorithmic}[1]
\REQUIRE Correction data $\{(x_i,c_i)\}_{i=1}^n$, base predictor $f_{\theta_0}$, decision oracle $z^\star(\cdot)$, parameters $\alpha,\lambda,\epsilon,\tau$
\STATE Record $\tilde\phi_i$, $\Theta_0$, $\hat c_i^0$, and $\bar z_i=z^\star(\hat c_i^0)$
\STATE Define $\hat c_{\alpha,i}(\Theta) =\hat c_i(\Theta)-(1-\alpha)\hat c_i^0$
\STATE Initialize the cut set $\mathcal W\gets\varnothing$
\REPEAT
\STATE Solve Eq.~\eqref{eq:cpr-program} with cuts $\mathcal W$; obtain multipliers $\eta$
\STATE $\mathcal W\gets\{w\in\mathcal W:\eta_w>\tau\}$
\STATE Initialize $\Delta\mathcal W\gets\varnothing$
\FOR{$i=1,\ldots,n$ in parallel}
\STATE $\tilde z_i\gets z^\star\!\left(\hat c_{\alpha,i}(\Theta)\right)$
\IF{$\hat c_{\alpha,i}(\Theta)^\top(\tilde z_i-\bar z_i)<-\epsilon$}
\STATE $\Delta\mathcal W\gets\Delta\mathcal W\cup\{(i,\tilde z_i)\}$
\ENDIF
\ENDFOR
\STATE $\mathcal W\gets\mathcal W\cup\Delta\mathcal W$
\UNTIL{$\Delta\mathcal W=\varnothing$}
\RETURN $f_{\mathrm{CPR}}(x)=\Theta\tilde\phi(x)$
\end{algorithmic}
\end{algorithm}

\definecolor{cprrow}{HTML}{E5E5E5}

\begin{table*}[t]
\centering
\begingroup\small
\setlength{\tabcolsep}{2.4pt}
\renewcommand{\arraystretch}{1.116}
\setlength{\aboverulesep}{0.6pt}\setlength{\belowrulesep}{0.8pt}

\begin{tabular}{clcccccccc}
\toprule
& & \multicolumn{2}{c}{Deg. 2} & \multicolumn{2}{c}{Deg. 4} & \multicolumn{2}{c}{Deg. 6} & \multicolumn{2}{c}{Deg. 8} \\
\cmidrule(lr){3-4}\cmidrule(lr){5-6}\cmidrule(lr){7-8}\cmidrule(lr){9-10}
Task & Method & Regret (\%) & MSE & Regret (\%) & MSE & Regret (\%) & MSE & Regret (\%) & MSE \\
\midrule
\multirow{11}{*}{\rotatebox[origin=c]{90}{Shortest Path}} & MSE & 0.135{\color[gray]{0.39}\kern.075em\textpm\kern.075em 0.037} & 0.004{\color[gray]{0.39}\kern.075em\textpm\kern.075em 0.001} & 1.967{\color[gray]{0.39}\kern.075em\textpm\kern.075em 0.565} & 0.094{\color[gray]{0.39}\kern.075em\textpm\kern.075em 0.012} & 6.561{\color[gray]{0.39}\kern.075em\textpm\kern.075em 1.514} & 0.676{\color[gray]{0.39}\kern.075em\textpm\kern.075em 0.092} & 15.428{\color[gray]{0.39}\kern.075em\textpm\kern.075em 3.085} & 4.234{\color[gray]{0.39}\kern.075em\textpm\kern.075em 0.895} \\
 & SPO+ & 0.081{\color[gray]{0.39}\kern.075em\textpm\kern.075em 0.034} & 1.199{\color[gray]{0.39}\kern.075em\textpm\kern.075em 0.074} & 0.766{\color[gray]{0.39}\kern.075em\textpm\kern.075em 0.263} & 1.251{\color[gray]{0.39}\kern.075em\textpm\kern.075em 0.054} & 2.195{\color[gray]{0.39}\kern.075em\textpm\kern.075em 1.037} & 2.661{\color[gray]{0.39}\kern.075em\textpm\kern.075em 0.271} & 4.402{\color[gray]{0.39}\kern.075em\textpm\kern.075em 1.927} & 8.576{\color[gray]{0.39}\kern.075em\textpm\kern.075em 0.803} \\
 & \cellcolor{cprrow}\hspace{0.55em}\textit{+ CPR} & \cellcolor{cprrow}0.080{\color[gray]{0.39}\kern.075em\textpm\kern.075em 0.031} & \cellcolor{cprrow}0.004{\color[gray]{0.39}\kern.075em\textpm\kern.075em 0.001} & \cellcolor{cprrow}0.821{\color[gray]{0.39}\kern.075em\textpm\kern.075em 0.242} & \cellcolor{cprrow}0.099{\color[gray]{0.39}\kern.075em\textpm\kern.075em 0.012} & \cellcolor{cprrow}2.225{\color[gray]{0.39}\kern.075em\textpm\kern.075em 0.933} & \cellcolor{cprrow}0.705{\color[gray]{0.39}\kern.075em\textpm\kern.075em 0.093} & \cellcolor{cprrow}4.768{\color[gray]{0.39}\kern.075em\textpm\kern.075em 1.918} & \cellcolor{cprrow}4.356{\color[gray]{0.39}\kern.075em\textpm\kern.075em 0.842} \\
 & PFYL & 0.082{\color[gray]{0.39}\kern.075em\textpm\kern.075em 0.027} & 13.979{\color[gray]{0.39}\kern.075em\textpm\kern.075em 2.657} & 0.809{\color[gray]{0.39}\kern.075em\textpm\kern.075em 0.330} & 6.867{\color[gray]{0.39}\kern.075em\textpm\kern.075em 3.131} & 2.320{\color[gray]{0.39}\kern.075em\textpm\kern.075em 0.764} & 5.931{\color[gray]{0.39}\kern.075em\textpm\kern.075em 1.741} & 5.078{\color[gray]{0.39}\kern.075em\textpm\kern.075em 2.292} & 9.542{\color[gray]{0.39}\kern.075em\textpm\kern.075em 0.994} \\
 & \cellcolor{cprrow}\hspace{0.55em}\textit{+ CPR} & \cellcolor{cprrow}0.082{\color[gray]{0.39}\kern.075em\textpm\kern.075em 0.027} & \cellcolor{cprrow}0.060{\color[gray]{0.39}\kern.075em\textpm\kern.075em 0.021} & \cellcolor{cprrow}0.804{\color[gray]{0.39}\kern.075em\textpm\kern.075em 0.326} & \cellcolor{cprrow}0.106{\color[gray]{0.39}\kern.075em\textpm\kern.075em 0.013} & \cellcolor{cprrow}2.391{\color[gray]{0.39}\kern.075em\textpm\kern.075em 0.733} & \cellcolor{cprrow}0.713{\color[gray]{0.39}\kern.075em\textpm\kern.075em 0.095} & \cellcolor{cprrow}5.175{\color[gray]{0.39}\kern.075em\textpm\kern.075em 2.366} & \cellcolor{cprrow}4.388{\color[gray]{0.39}\kern.075em\textpm\kern.075em 0.872} \\
 & DBB & 0.455{\color[gray]{0.39}\kern.075em\textpm\kern.075em 0.283} & 1.657{\color[gray]{0.39}\kern.075em\textpm\kern.075em 0.335} & 4.736{\color[gray]{0.39}\kern.075em\textpm\kern.075em 1.253} & 1.292{\color[gray]{0.39}\kern.075em\textpm\kern.075em 0.028} & 9.759{\color[gray]{0.39}\kern.075em\textpm\kern.075em 2.174} & 2.519{\color[gray]{0.39}\kern.075em\textpm\kern.075em 0.280} & 17.851{\color[gray]{0.39}\kern.075em\textpm\kern.075em 6.004} & 8.141{\color[gray]{0.39}\kern.075em\textpm\kern.075em 1.344} \\
 & \cellcolor{cprrow}\hspace{0.55em}\textit{+ CPR} & \cellcolor{cprrow}0.443{\color[gray]{0.39}\kern.075em\textpm\kern.075em 0.290} & \cellcolor{cprrow}0.006{\color[gray]{0.39}\kern.075em\textpm\kern.075em 0.001} & \cellcolor{cprrow}4.378{\color[gray]{0.39}\kern.075em\textpm\kern.075em 1.193} & \cellcolor{cprrow}0.137{\color[gray]{0.39}\kern.075em\textpm\kern.075em 0.020} & \cellcolor{cprrow}9.418{\color[gray]{0.39}\kern.075em\textpm\kern.075em 2.598} & \cellcolor{cprrow}0.788{\color[gray]{0.39}\kern.075em\textpm\kern.075em 0.130} & \cellcolor{cprrow}16.563{\color[gray]{0.39}\kern.075em\textpm\kern.075em 4.985} & \cellcolor{cprrow}4.511{\color[gray]{0.39}\kern.075em\textpm\kern.075em 0.906} \\
 & LAVA & 0.104{\color[gray]{0.39}\kern.075em\textpm\kern.075em 0.036} & 1.160{\color[gray]{0.39}\kern.075em\textpm\kern.075em 0.039} & 0.851{\color[gray]{0.39}\kern.075em\textpm\kern.075em 0.385} & 1.193{\color[gray]{0.39}\kern.075em\textpm\kern.075em 0.058} & 2.483{\color[gray]{0.39}\kern.075em\textpm\kern.075em 0.997} & 2.371{\color[gray]{0.39}\kern.075em\textpm\kern.075em 0.258} & 6.189{\color[gray]{0.39}\kern.075em\textpm\kern.075em 2.365} & 7.887{\color[gray]{0.39}\kern.075em\textpm\kern.075em 1.356} \\
 & \cellcolor{cprrow}\hspace{0.55em}\textit{+ CPR} & \cellcolor{cprrow}0.098{\color[gray]{0.39}\kern.075em\textpm\kern.075em 0.041} & \cellcolor{cprrow}0.005{\color[gray]{0.39}\kern.075em\textpm\kern.075em 0.001} & \cellcolor{cprrow}0.894{\color[gray]{0.39}\kern.075em\textpm\kern.075em 0.362} & \cellcolor{cprrow}0.100{\color[gray]{0.39}\kern.075em\textpm\kern.075em 0.013} & \cellcolor{cprrow}2.590{\color[gray]{0.39}\kern.075em\textpm\kern.075em 1.044} & \cellcolor{cprrow}0.712{\color[gray]{0.39}\kern.075em\textpm\kern.075em 0.096} & \cellcolor{cprrow}6.512{\color[gray]{0.39}\kern.075em\textpm\kern.075em 2.553} & \cellcolor{cprrow}4.397{\color[gray]{0.39}\kern.075em\textpm\kern.075em 0.875} \\
 & PEAR & 0.104{\color[gray]{0.39}\kern.075em\textpm\kern.075em 0.038} & 0.010{\color[gray]{0.39}\kern.075em\textpm\kern.075em 0.011} & 0.774{\color[gray]{0.39}\kern.075em\textpm\kern.075em 0.267} & 0.162{\color[gray]{0.39}\kern.075em\textpm\kern.075em 0.067} & 2.138{\color[gray]{0.39}\kern.075em\textpm\kern.075em 0.762} & 0.782{\color[gray]{0.39}\kern.075em\textpm\kern.075em 0.099} & 4.246{\color[gray]{0.39}\kern.075em\textpm\kern.075em 1.105} & 5.234{\color[gray]{0.39}\kern.075em\textpm\kern.075em 1.318} \\
 & \cellcolor{cprrow}\hspace{0.55em}\textit{+ CPR} & \cellcolor{cprrow}0.102{\color[gray]{0.39}\kern.075em\textpm\kern.075em 0.032} & \cellcolor{cprrow}0.004{\color[gray]{0.39}\kern.075em\textpm\kern.075em 0.001} & \cellcolor{cprrow}0.793{\color[gray]{0.39}\kern.075em\textpm\kern.075em 0.262} & \cellcolor{cprrow}0.098{\color[gray]{0.39}\kern.075em\textpm\kern.075em 0.012} & \cellcolor{cprrow}2.252{\color[gray]{0.39}\kern.075em\textpm\kern.075em 0.746} & \cellcolor{cprrow}0.701{\color[gray]{0.39}\kern.075em\textpm\kern.075em 0.090} & \cellcolor{cprrow}4.439{\color[gray]{0.39}\kern.075em\textpm\kern.075em 1.500} & \cellcolor{cprrow}4.359{\color[gray]{0.39}\kern.075em\textpm\kern.075em 0.868} \\
\midrule
\multirow{11}{*}{\rotatebox[origin=c]{90}{Knapsack}} & MSE & 0.350{\color[gray]{0.39}\kern.075em\textpm\kern.075em 0.020} & 0.181{\color[gray]{0.39}\kern.075em\textpm\kern.075em 0.015} & 0.922{\color[gray]{0.39}\kern.075em\textpm\kern.075em 0.066} & 2.671{\color[gray]{0.39}\kern.075em\textpm\kern.075em 0.295} & 1.717{\color[gray]{0.39}\kern.075em\textpm\kern.075em 0.226} & 22.577{\color[gray]{0.39}\kern.075em\textpm\kern.075em 3.551} & 2.285{\color[gray]{0.39}\kern.075em\textpm\kern.075em 0.205} & 139.416{\color[gray]{0.39}\kern.075em\textpm\kern.075em 24.154} \\
 & SPO+ & 0.299{\color[gray]{0.39}\kern.075em\textpm\kern.075em 0.018} & 5.594{\color[gray]{0.39}\kern.075em\textpm\kern.075em 0.133} & 0.393{\color[gray]{0.39}\kern.075em\textpm\kern.075em 0.044} & 6.697{\color[gray]{0.39}\kern.075em\textpm\kern.075em 0.502} & 0.615{\color[gray]{0.39}\kern.075em\textpm\kern.075em 0.067} & 26.577{\color[gray]{0.39}\kern.075em\textpm\kern.075em 3.559} & 0.773{\color[gray]{0.39}\kern.075em\textpm\kern.075em 0.087} & 146.158{\color[gray]{0.39}\kern.075em\textpm\kern.075em 26.252} \\
 & \cellcolor{cprrow}\hspace{0.55em}\textit{+ CPR} & \cellcolor{cprrow}0.285{\color[gray]{0.39}\kern.075em\textpm\kern.075em 0.017} & \cellcolor{cprrow}0.627{\color[gray]{0.39}\kern.075em\textpm\kern.075em 0.143} & \cellcolor{cprrow}0.388{\color[gray]{0.39}\kern.075em\textpm\kern.075em 0.043} & \cellcolor{cprrow}4.953{\color[gray]{0.39}\kern.075em\textpm\kern.075em 0.375} & \cellcolor{cprrow}0.607{\color[gray]{0.39}\kern.075em\textpm\kern.075em 0.066} & \cellcolor{cprrow}24.722{\color[gray]{0.39}\kern.075em\textpm\kern.075em 3.286} & \cellcolor{cprrow}0.779{\color[gray]{0.39}\kern.075em\textpm\kern.075em 0.089} & \cellcolor{cprrow}138.224{\color[gray]{0.39}\kern.075em\textpm\kern.075em 24.680} \\
 & PFYL & 0.777{\color[gray]{0.39}\kern.075em\textpm\kern.075em 0.043} & 17.445{\color[gray]{0.39}\kern.075em\textpm\kern.075em 0.465} & 0.634{\color[gray]{0.39}\kern.075em\textpm\kern.075em 0.032} & 18.437{\color[gray]{0.39}\kern.075em\textpm\kern.075em 1.233} & 0.876{\color[gray]{0.39}\kern.075em\textpm\kern.075em 0.056} & 46.174{\color[gray]{0.39}\kern.075em\textpm\kern.075em 5.963} & 1.384{\color[gray]{0.39}\kern.075em\textpm\kern.075em 0.213} & 194.267{\color[gray]{0.39}\kern.075em\textpm\kern.075em 32.116} \\
 & \cellcolor{cprrow}\hspace{0.55em}\textit{+ CPR} & \cellcolor{cprrow}0.759{\color[gray]{0.39}\kern.075em\textpm\kern.075em 0.036} & \cellcolor{cprrow}15.678{\color[gray]{0.39}\kern.075em\textpm\kern.075em 0.550} & \cellcolor{cprrow}0.606{\color[gray]{0.39}\kern.075em\textpm\kern.075em 0.029} & \cellcolor{cprrow}17.116{\color[gray]{0.39}\kern.075em\textpm\kern.075em 1.216} & \cellcolor{cprrow}0.864{\color[gray]{0.39}\kern.075em\textpm\kern.075em 0.064} & \cellcolor{cprrow}43.291{\color[gray]{0.39}\kern.075em\textpm\kern.075em 5.486} & \cellcolor{cprrow}1.361{\color[gray]{0.39}\kern.075em\textpm\kern.075em 0.225} & \cellcolor{cprrow}182.398{\color[gray]{0.39}\kern.075em\textpm\kern.075em 29.435} \\
 & DBB & 2.374{\color[gray]{0.39}\kern.075em\textpm\kern.075em 0.387} & 12.958{\color[gray]{0.39}\kern.075em\textpm\kern.075em 0.304} & 1.143{\color[gray]{0.39}\kern.075em\textpm\kern.075em 0.185} & 12.654{\color[gray]{0.39}\kern.075em\textpm\kern.075em 0.718} & 1.582{\color[gray]{0.39}\kern.075em\textpm\kern.075em 0.727} & 31.347{\color[gray]{0.39}\kern.075em\textpm\kern.075em 5.012} & 1.946{\color[gray]{0.39}\kern.075em\textpm\kern.075em 1.002} & 148.396{\color[gray]{0.39}\kern.075em\textpm\kern.075em 26.752} \\
 & \cellcolor{cprrow}\hspace{0.55em}\textit{+ CPR} & \cellcolor{cprrow}2.352{\color[gray]{0.39}\kern.075em\textpm\kern.075em 0.385} & \cellcolor{cprrow}8.441{\color[gray]{0.39}\kern.075em\textpm\kern.075em 0.586} & \cellcolor{cprrow}1.133{\color[gray]{0.39}\kern.075em\textpm\kern.075em 0.190} & \cellcolor{cprrow}7.875{\color[gray]{0.39}\kern.075em\textpm\kern.075em 0.585} & \cellcolor{cprrow}1.578{\color[gray]{0.39}\kern.075em\textpm\kern.075em 0.724} & \cellcolor{cprrow}25.548{\color[gray]{0.39}\kern.075em\textpm\kern.075em 2.857} & \cellcolor{cprrow}1.965{\color[gray]{0.39}\kern.075em\textpm\kern.075em 1.000} & \cellcolor{cprrow}134.349{\color[gray]{0.39}\kern.075em\textpm\kern.075em 22.449} \\
 & LAVA & 0.439{\color[gray]{0.39}\kern.075em\textpm\kern.075em 0.043} & 10.973{\color[gray]{0.39}\kern.075em\textpm\kern.075em 0.675} & 0.477{\color[gray]{0.39}\kern.075em\textpm\kern.075em 0.020} & 16.272{\color[gray]{0.39}\kern.075em\textpm\kern.075em 1.856} & 0.820{\color[gray]{0.39}\kern.075em\textpm\kern.075em 0.060} & 50.649{\color[gray]{0.39}\kern.075em\textpm\kern.075em 6.299} & 1.351{\color[gray]{0.39}\kern.075em\textpm\kern.075em 0.223} & 205.001{\color[gray]{0.39}\kern.075em\textpm\kern.075em 34.824} \\
 & \cellcolor{cprrow}\hspace{0.55em}\textit{+ CPR} & \cellcolor{cprrow}0.419{\color[gray]{0.39}\kern.075em\textpm\kern.075em 0.040} & \cellcolor{cprrow}5.519{\color[gray]{0.39}\kern.075em\textpm\kern.075em 0.711} & \cellcolor{cprrow}0.467{\color[gray]{0.39}\kern.075em\textpm\kern.075em 0.025} & \cellcolor{cprrow}10.152{\color[gray]{0.39}\kern.075em\textpm\kern.075em 1.802} & \cellcolor{cprrow}0.819{\color[gray]{0.39}\kern.075em\textpm\kern.075em 0.062} & \cellcolor{cprrow}38.610{\color[gray]{0.39}\kern.075em\textpm\kern.075em 5.411} & \cellcolor{cprrow}1.303{\color[gray]{0.39}\kern.075em\textpm\kern.075em 0.236} & \cellcolor{cprrow}179.249{\color[gray]{0.39}\kern.075em\textpm\kern.075em 34.475} \\
 & PEAR & 0.287{\color[gray]{0.39}\kern.075em\textpm\kern.075em 0.007} & 2.540{\color[gray]{0.39}\kern.075em\textpm\kern.075em 2.829} & 0.315{\color[gray]{0.39}\kern.075em\textpm\kern.075em 0.020} & 12.947{\color[gray]{0.39}\kern.075em\textpm\kern.075em 2.246} & 0.388{\color[gray]{0.39}\kern.075em\textpm\kern.075em 0.032} & 43.336{\color[gray]{0.39}\kern.075em\textpm\kern.075em 5.544} & 0.437{\color[gray]{0.39}\kern.075em\textpm\kern.075em 0.043} & 187.622{\color[gray]{0.39}\kern.075em\textpm\kern.075em 33.213} \\
 & \cellcolor{cprrow}\hspace{0.55em}\textit{+ CPR} & \cellcolor{cprrow}0.287{\color[gray]{0.39}\kern.075em\textpm\kern.075em 0.011} & \cellcolor{cprrow}0.305{\color[gray]{0.39}\kern.075em\textpm\kern.075em 0.142} & \cellcolor{cprrow}0.317{\color[gray]{0.39}\kern.075em\textpm\kern.075em 0.018} & \cellcolor{cprrow}4.751{\color[gray]{0.39}\kern.075em\textpm\kern.075em 0.511} & \cellcolor{cprrow}0.396{\color[gray]{0.39}\kern.075em\textpm\kern.075em 0.032} & \cellcolor{cprrow}25.471{\color[gray]{0.39}\kern.075em\textpm\kern.075em 3.885} & \cellcolor{cprrow}0.440{\color[gray]{0.39}\kern.075em\textpm\kern.075em 0.038} & \cellcolor{cprrow}141.711{\color[gray]{0.39}\kern.075em\textpm\kern.075em 26.895} \\
\bottomrule
\end{tabular}
\endgroup
\caption{Synthetic benchmarks. Normalized regret (\%, $\downarrow$) and test MSE ($\downarrow$), mean $\pm$ std over 5 seeds. Each decision-focused base is followed by the same model after CPR (shaded). The MSE model is reported as trained and defines the accuracy reference.}
\label{tab:indist}
\end{table*}

\subsection{Decision-Preserving Correction}
\label{subsec:anchored-region}

The optimality cone $\mathcal K_i$ contains every cost vector for which $\bar z_i$ is optimal, including boundary points that may admit multiple optimal decisions. CPR uses $\hat c_i^0$ to anchor the cone.
\begin{equation}
\mathcal A_i^\alpha
=
(1-\alpha)\hat c_i^0+\mathcal K_i,
\qquad
\alpha\in[0,1].
\label{eq:anchored-region}
\end{equation}
CPR enforces this constraint by requiring $\hat c_{\alpha,i}(\Theta)=\hat c_i(\Theta)-(1-\alpha)\hat c_i^0\in\mathcal K_i$. By construction, $\hat c_i^0\in\mathcal A_i^\alpha\subseteq\mathcal K_i$, so $\Theta_0$ is feasible and every feasible $\Theta$ keeps $\bar z_i$ optimal. If $\bar z_i$ is unique under $\hat c_i^0$ and $\alpha<1$, it remains unique throughout $\mathcal A_i^\alpha$. The regions are nested, with $\mathcal A_i^{\alpha_1}\subseteq\mathcal A_i^{\alpha_2}$ whenever $\alpha_1\leq\alpha_2$. These properties are explained in Appendix~B.2.

For $\lambda\geq0$, CPR then jointly fits $\Theta$ over all correction instances under these anchored constraints.
\begin{equation}
\begin{aligned}
\min_{\Theta}\quad
&\frac{1}{2n}\sum_{i=1}^n
\|\Theta\tilde\phi_i-c_i\|_2^2
+
\frac{\lambda}{2}\|\Theta-\Theta_0\|_F^2\\
\mathrm{s.t.}\quad
&\Theta\tilde\phi_i\in\mathcal A_i^\alpha,
\qquad i=1,\ldots,n.
\end{aligned}
\label{eq:cpr-program}
\end{equation}
The resulting predictor is $f_{\mathrm{CPR}}(x)=\Theta^\star\tilde\phi(x)$. Here $\alpha$ controls region size and $\lambda$ regularizes $\Theta$ toward $\Theta_0$. These parameters do not weight a decision loss. \rev{With $\mathcal H$ the class in Eq.~\eqref{eq:correction-model}, the optimal value of Problem~\eqref{eq:cpr-program} lies between $M_{\mathcal H}$ and $M_0$ and is nonincreasing in $\alpha$.} We use $\alpha=0.9$ throughout, with sensitivity results \rev{in} Appendix~C.7.

\subsection{Recovery Guarantees}
\label{subsec:cpr-guarantees}

\rev{The following guarantees hold on the correction instances.}

\begin{theorem}[Prediction and decision guarantees]
\label{thm:cpr-guarantees}
Problem~\eqref{eq:cpr-program} is a convex quadratic program, and $\Theta_0$ is feasible. Every solution $\Theta^\star$ satisfies
\begin{align}
\frac{1}{2n}\sum_{i=1}^n
\|\Theta^\star\tilde\phi_i-c_i\|_2^2
&\leq
\frac{1}{2n}\sum_{i=1}^n
\|\hat c_i^0-c_i\|_2^2,
\label{eq:cpr-guarantees}\\
\bar z_i
&\in
\mathcal Z^\star(\Theta^\star\tilde\phi_i),
\qquad i=1,\ldots,n.
\notag
\end{align}
If $\mathcal Z^\star(\hat c_i^0)=\{\bar z_i\}$ for every $i$ and $\alpha<1$, then
\begin{equation}
z^\star(\Theta^\star\tilde\phi_i)=\bar z_i,
\qquad
\mathcal R(\Theta^\star\tilde\phi_i;c_i)
=
\mathcal R(\hat c_i^0;c_i)
\label{eq:cpr-decision-guarantee}
\end{equation}
for every correction instance. If $\lambda>0$, the solution is unique.
\end{theorem}

Theorem~\ref{thm:cpr-guarantees} follows from the feasibility of $\Theta_0$ and the containment of each $\mathcal A_i^\alpha$ in $\mathcal K_i$. The full proof appears in Appendix~A.3. \rev{Under uniqueness and $\alpha<1$, the decision guarantee holds for every feasible $\Theta$, not only at the optimizer, as shown in Appendix~A.4. Regret is then constant over the feasible set, so adding it to the objective cannot change the CPR minimizers.} Out-of-sample behavior and integer extensions are discussed in Appendix~B.

\subsection{CPR with Optimality Cuts}
\label{subsec:sparse-qp}

\rev{The constraint $\Theta\tilde\phi_i\in\mathcal A_i^\alpha$ is equivalent to one linear inequality for every feasible decision,}
\begin{equation}
\hat c_{\alpha,i}(\Theta)^\top(z-\bar z_i)\geq0,
\qquad z\in\mathcal Z\rev{,}
\label{eq:optimality-cut}
\end{equation}
\rev{which we call an \emph{optimality cut}. Enforcing LP optimality through dual variables~\cite{boyd2004convex} introduces a separate set of multipliers for each instance. Only a small fraction of the cuts are typically active at the solution. Algorithm~\ref{alg:cpr} therefore adds a cut only when it is violated~\cite{mutapcic2009cutting}. On shortest path with $1{,}000$ correction instances, the full formulation has $57{,}240$ variables, whereas Algorithm~\ref{alg:cpr} keeps $240$ variables and about $84$ cuts, as shown in Appendix~E.1.}

\rev{Line 1 fixes the base predictions and decisions. Each round $t$ solves Problem~\eqref{eq:cpr-program} with only the cuts $\mathcal W^t$ collected so far, giving $\Theta^t$, and drops inactive cuts (lines 5 and 6). It then solves the downstream problem once per instance at the anchor-adjusted prediction (line 9). If the returned decision $\tilde z_i$ is cheaper than $\bar z_i$, the base decision is no longer optimal and the cut for $z=\tilde z_i$ is added (lines 10 and 11). The algorithm stops when a full pass adds no cut.}

\begin{proposition}[Finite convergence of optimality cuts]
\label{prop:constraint-generation}
Suppose $\mathcal Z$ is a polytope, the oracle returns an optimal vertex, and each round is solved exactly. With $\epsilon=0$ and no cut removal, Algorithm~\ref{alg:cpr} solves Problem~\eqref{eq:cpr-program} globally after at most $n|\operatorname{vert}(\mathcal Z)|$ cut additions.
\end{proposition}

Each round relaxes Problem~\eqref{eq:cpr-program}. When a complete pass finds no violations, its solution is feasible and hence globally optimal. The proof appears in Appendix~A.5. With $\epsilon>0$, termination certifies cut feasibility only to the chosen tolerance. Pruned cuts are checked again by separation, but the finite bound requires their retention. Additional implementation details appear in Appendix~B.4.

\begin{table}[t]
\centering
\begingroup\small
\setlength{\tabcolsep}{2.13pt}
\renewcommand{\arraystretch}{1.188}
\setlength{\aboverulesep}{0.6pt}\setlength{\belowrulesep}{0.8pt}

\begin{tabular}{lcccc}
\toprule
& \multicolumn{2}{c}{Energy-1} & \multicolumn{2}{c}{Energy-2} \\
\cmidrule(lr){2-3}\cmidrule(lr){4-5}
Method & Regret (\%) & MSE & Regret (\%) & MSE \\
\midrule
MSE
& 2.0130{\color[gray]{0.39}\kern.075em\textpm\kern.075em 0.2570} &1348{\color[gray]{0.39}\kern.075em\textpm\kern.075em 113} &2.6052{\color[gray]{0.39}\kern.075em\textpm\kern.075em 0.1479} &1348{\color[gray]{0.39}\kern.075em\textpm\kern.075em 113} \\
SPO+ & 1.6262{\color[gray]{0.39}\kern.075em\textpm\kern.075em 0.1404} & 4114{\color[gray]{0.39}\kern.075em\textpm\kern.075em 728} & 2.0775{\color[gray]{0.39}\kern.075em\textpm\kern.075em 0.2127} & 5906{\color[gray]{0.39}\kern.075em\textpm\kern.075em 447} \\
\cellcolor{cprrow}\hspace{0.55em}\textit{+ CPR} & \cellcolor{cprrow}1.6255{\color[gray]{0.39}\kern.075em\textpm\kern.075em 0.1408} & \cellcolor{cprrow}757{\color[gray]{0.39}\kern.075em\textpm\kern.075em 70} & \cellcolor{cprrow}2.0779{\color[gray]{0.39}\kern.075em\textpm\kern.075em 0.2114} & \cellcolor{cprrow}749{\color[gray]{0.39}\kern.075em\textpm\kern.075em 70} \\
PFYL & 1.6874{\color[gray]{0.39}\kern.075em\textpm\kern.075em 0.1680} & 4456{\color[gray]{0.39}\kern.075em\textpm\kern.075em 496} & 2.0901{\color[gray]{0.39}\kern.075em\textpm\kern.075em 0.3378} & 5434{\color[gray]{0.39}\kern.075em\textpm\kern.075em 247} \\
\cellcolor{cprrow}\hspace{0.55em}\textit{+ CPR} & \cellcolor{cprrow}1.6868{\color[gray]{0.39}\kern.075em\textpm\kern.075em 0.1659} & \cellcolor{cprrow}761{\color[gray]{0.39}\kern.075em\textpm\kern.075em 83} & \cellcolor{cprrow}2.0925{\color[gray]{0.39}\kern.075em\textpm\kern.075em 0.3402} & \cellcolor{cprrow}842{\color[gray]{0.39}\kern.075em\textpm\kern.075em 81} \\
DBB & 1.7605{\color[gray]{0.39}\kern.075em\textpm\kern.075em 0.2089} & 5520{\color[gray]{0.39}\kern.075em\textpm\kern.075em 155} & 2.0058{\color[gray]{0.39}\kern.075em\textpm\kern.075em 0.1906} & 5355{\color[gray]{0.39}\kern.075em\textpm\kern.075em 220} \\
\cellcolor{cprrow}\hspace{0.55em}\textit{+ CPR} & \cellcolor{cprrow}1.7597{\color[gray]{0.39}\kern.075em\textpm\kern.075em 0.2073} & \cellcolor{cprrow}765{\color[gray]{0.39}\kern.075em\textpm\kern.075em 120} & \cellcolor{cprrow}2.0058{\color[gray]{0.39}\kern.075em\textpm\kern.075em 0.1904} & \cellcolor{cprrow}785{\color[gray]{0.39}\kern.075em\textpm\kern.075em 71} \\
LAVA & 1.6816{\color[gray]{0.39}\kern.075em\textpm\kern.075em 0.2390} & 5010{\color[gray]{0.39}\kern.075em\textpm\kern.075em 374} & 2.0181{\color[gray]{0.39}\kern.075em\textpm\kern.075em 0.2189} & 5377{\color[gray]{0.39}\kern.075em\textpm\kern.075em 294} \\
\cellcolor{cprrow}\hspace{0.55em}\textit{+ CPR} & \cellcolor{cprrow}1.6783{\color[gray]{0.39}\kern.075em\textpm\kern.075em 0.2366} & \cellcolor{cprrow}726{\color[gray]{0.39}\kern.075em\textpm\kern.075em 89} & \cellcolor{cprrow}2.0201{\color[gray]{0.39}\kern.075em\textpm\kern.075em 0.2196} & \cellcolor{cprrow}782{\color[gray]{0.39}\kern.075em\textpm\kern.075em 75} \\
PEAR & 1.6364{\color[gray]{0.39}\kern.075em\textpm\kern.075em 0.1632} & 5186{\color[gray]{0.39}\kern.075em\textpm\kern.075em 281} & 2.1101{\color[gray]{0.39}\kern.075em\textpm\kern.075em 0.2098} & 4378{\color[gray]{0.39}\kern.075em\textpm\kern.075em \rev{670}} \\
\cellcolor{cprrow}\hspace{0.55em}\textit{+ CPR} & \cellcolor{cprrow}1.6368{\color[gray]{0.39}\kern.075em\textpm\kern.075em 0.1650} & \cellcolor{cprrow}760{\color[gray]{0.39}\kern.075em\textpm\kern.075em 72} & \cellcolor{cprrow}2.1063{\color[gray]{0.39}\kern.075em\textpm\kern.075em 0.2071} & \cellcolor{cprrow}770{\color[gray]{0.39}\kern.075em\textpm\kern.075em 78} \\
\bottomrule
\end{tabular}
\endgroup
\caption{Cost-Aware Energy Scheduling. Normalized regret (\%, $\downarrow$) and test MSE ($\downarrow$), mean $\pm$ std over 5 seeds. Each base is followed by the same model after CPR (shaded).}
\label{tab:energy}
\end{table}

\begin{figure}[t]
\centering
\includegraphics[width=\columnwidth]{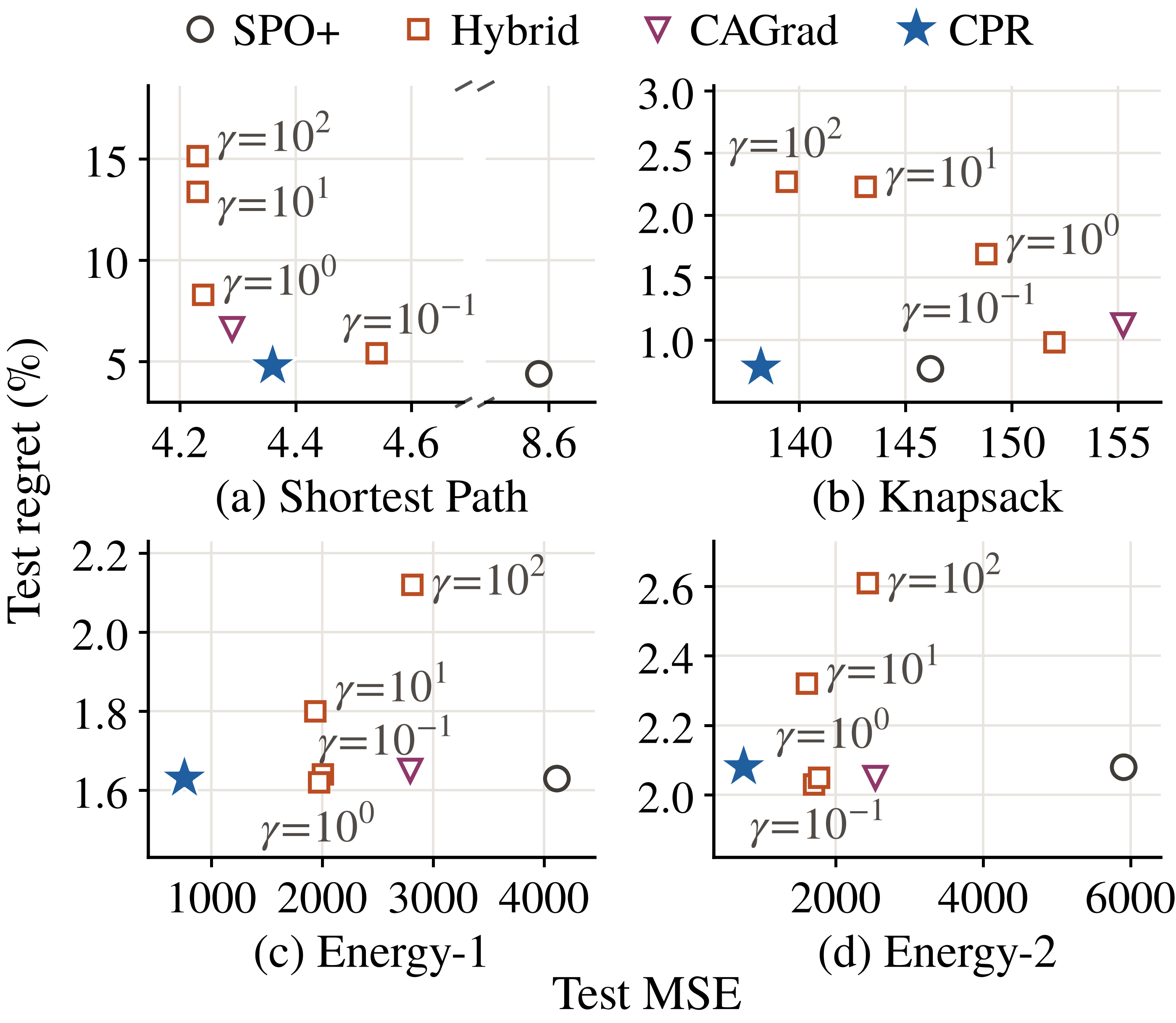}
\caption{Comparing against hybrid objectives. Each panel places the trained SPO+ base, Eq.~\eqref{eq:scalarized-objective} swept over the weight $\gamma$ on the prediction loss, CAGrad, and CPR on the same axes, for the synthetic tasks at degree~8 and the two energy scheduling instances. Lower left is better.}
\label{fig:alternatives}
\end{figure}

\section{Experiments}
\label{sec:experiments}

We evaluate CPR on standard DFL benchmarks and on a real-world energy scheduling problem. For predictors trained by a range of DFL methods, we report normalized regret and MSE before and after correction. We then compare against training for both objectives jointly, and ask whether the recovered accuracy remains useful once the downstream problem changes. \rev{Appendices~C and~E give details and further results.}

\paragraph{Baselines.}
We correct five decision-focused predictors spanning the main gradient constructions: SPO+~\cite{elmachtoub2022smart}, a convex regret surrogate; PFYL~\cite{berthet2020learning}, estimating gradients from perturbed decisions; DBB~\rev{\cite{vlastelica2020differentiation}}, interpolating the solver response; LAVA~\rev{\cite{berden2025solver}}, a solver-free surrogate; and PEAR~\cite{lee2026pear}, projecting the prediction error gradient onto the decision-relevant subspace. An MSE-trained model, using no decision information, serves as an accuracy reference.

\paragraph{Metrics.}
Every base predictor is trained once and then corrected. We report test MSE and normalized regret, $\sum_i\mathcal R(\hat c_i;c_i)/\sum_i|c_i^\top z^\star(c_i)|$, over 5 random seeds.

\subsection{Synthetic Benchmarks}
\label{sec:synthetic-experiments}

\paragraph{Setup.}
We use the Shortest Path and Knapsack benchmarks provided by PyEPO~\cite{tang2022pyepo}, following the experimental setup of \citet{lee2026pear}. In Shortest Path, the predictor estimates the costs of the $40$ edges in a $5\times5$ grid, whereas in Knapsack, it estimates the values of $100$ items. The objective coefficients are generated from Gaussian features through a polynomial mapping whose degree controls nonlinearity; we consider degrees $2$, $4$, $6$, and $8$. Each base predictor is \rev{linear}, so CPR corrects the entire predictor. For Knapsack, we construct the cones from the active constraints of the LP relaxation at the relaxed solution.

\begin{figure*}[t]
\centering
\includegraphics[width=\textwidth]{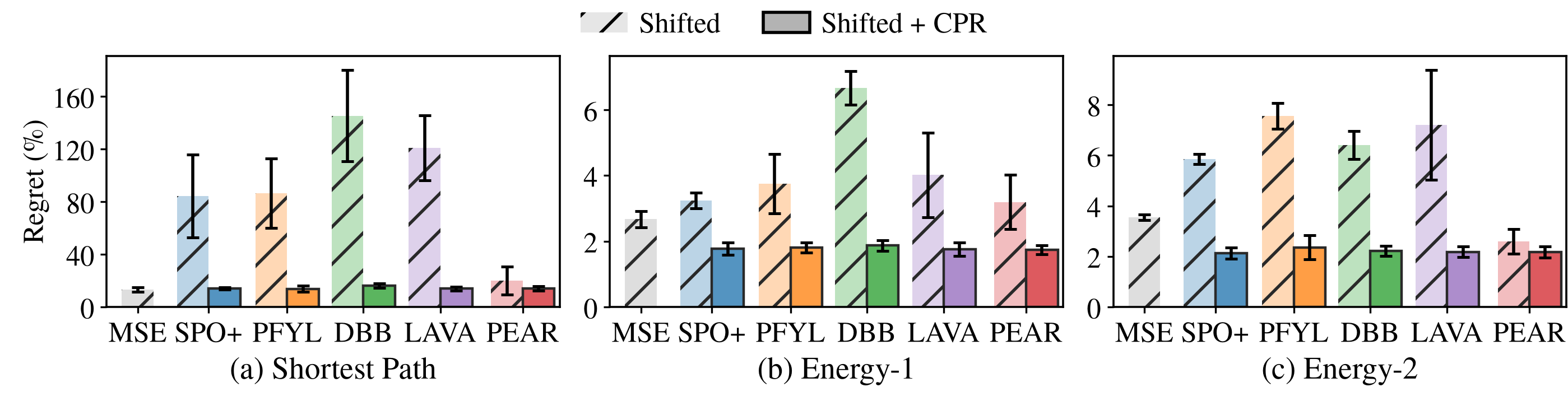}
\caption{Regret after changing the downstream problem at evaluation. {(a)} The arc directions and the origin--destination pair are changed in shortest path. {(b--c)} Machine on/off states, idle power, and switching costs are added to Energy-1 and Energy-2, with idle-power multiplier $\rho=0.5$. Hatched bars are the uncorrected predictors and solid bars the same predictors after CPR.}
\label{fig:shift}
\end{figure*}

\paragraph{Results.}
Table~\ref{tab:indist} shows CPR recovering prediction error while regret stays nearly unchanged. On shortest path, every base approaches the MSE-trained model's accuracy. Regret rises by only $0.4$ percentage points, and falls for DBB. Knapsack recovers less. The shortest-path polytope is integral, so its cones are exact for the decisions returned, whereas the knapsack cones are anchored at the relaxed optimizer, so feasibility constrains that solution rather than the binary decision the solver returns. Decision quality is maintained empirically regardless, with negligible regret change at every setting. Recovery also varies across bases, and regret does not order it: at the hardest degree DBB has worse regret than PFYL yet lower prediction error and larger recovery. \rev{This is expected, since} regret identifies which cone a prediction lies in but not where inside, so the position is set by the gradient estimator and the recoverable error follows it.

\rev{The cones are needed to preserve decisions rather than to reduce prediction error. Without them, Problem~\eqref{eq:cpr-program} is a ridge refit of the same layer that reaches slightly lower MSE, but at degree 8 its SPO+ regret is $16.47\%$ against $4.77\%$ under CPR on shortest path and $3.64\%$ against $0.78\%$ on knapsack, as reported in Appendix~E.4.}

\subsection{Real-World Energy-Cost Aware Scheduling}
\label{sec:energy-experiments}

\paragraph{Setup.}
\rev{We follow the experimental setup of \citet{mandi2022decision} for Energy-1 and Energy-2. The predictor estimates the ex-post system marginal price for each half-hour slot from the day-ahead price and other features of that slot. The optimizer uses the predicted prices to schedule non-preemptive tasks at minimum cost subject to machine capacity constraints (Appendices~C.1 and~D).}

\paragraph{Results.}
Table~\ref{tab:energy} shows the same pattern on the real scheduling problem: prediction error drops sharply for every base on both instances and concentrates in a similar band regardless of its start, while regret changes by at most $0.004$ percentage points. The corrected error falls below that of the MSE-trained model, since every trained predictor shares the same training budget while the correction solves a convex quadratic program over a frozen representation to optimality.

\rev{With $1{,}000$ correction instances, CPR takes $7.8$ seconds on shortest path and $98$ seconds on knapsack on average over the five bases. This amounts to $11\%$ and $19\%$ of the corresponding DFL training times. Appendix~E.7 reports runtimes for energy scheduling and larger problems.}

\subsection{Comparing against Hybrid Objectives}
\label{sec:alternatives}

\paragraph{Setup.}
We compare against training for MSE and regret jointly. \rev{We vary the weight $\gamma$ in Eq.~\eqref{eq:scalarized-objective} on a logarithmic grid and include the original SPO+ predictor at $\gamma=0$. CAGrad~\cite{liu2021conflict} instead adjusts the update direction to account for conflicts between the two gradients. Both comparisons use SPO+ and the training protocol of the corresponding task.}

\paragraph{Results.}
\rev{Figure~\ref{fig:alternatives} shows a trade-off on both synthetic tasks. As $\gamma$ increases, MSE falls but regret rises. On shortest path, for example, the hybrid objective at $\gamma=1$ yields slightly lower MSE than CPR ($4.24$ versus $4.36$), but regret rises to $8.30\%$ compared with $4.77\%$ for CPR. CAGrad yields an MSE of $4.29$ and regret of $6.63\%$. On the two energy instances, a larger weight on prediction loss does not consistently reduce MSE. On both instances and on knapsack, CPR achieves lower MSE than CAGrad and every hybrid objective tested.} A weighted sum balances the two quantities on average and can move individual instances the wrong way, whereas the cone constraints act on each instance separately.

\subsection{Robustness under Problem Shifts}
\label{sec:constraint-shift}

\paragraph{Setup.}
DFL is usually evaluated with a fixed downstream problem, yet deployment may change resource limits, policies, or cost structures. Retraining requires labels and the original pipeline, whereas CPR is a single convex program applied to the deployed model. We study shortest path and energy scheduling, where coefficient errors can substantially alter decisions, fitting once and changing only the problem at evaluation. In shortest path, we move the terminal pair from the top-left and bottom-right corners to the bottom-left and top-right corners and reorient the arcs accordingly. In energy, we fit on task power alone and then add machine on/off states, idle power, and switching costs at $\rho=0.5$. Since Theorem~\ref{thm:cpr-guarantees} applies only to the fitted problem, we test whether the recovered accuracy transfers beyond it.

\paragraph{Results.}
\rev{In Figure~\ref{fig:shift}, four of the five decision-focused predictors deteriorate on shortest path} to between $84\%$ and $145\%$ regret, while PEAR degrades less at $20.2\%$ and the MSE-trained model remains at $13.2\%$, reversing the original ordering. CPR brings all five predictors to between $13.9\%$ and $16.4\%$, close to the MSE-trained model. On energy, the corrected predictors outperform that model on both instances. Neither the predictors nor the correction sees the changed problem during fitting, so these gains require no refitting. \rev{In these two shifts, errors that were decision-irrelevant for the fitted problem became consequential once it changed, and removing them lowered regret.}

\section{Conclusion}
\label{sec:conclusion}

Regret sees a prediction only through the decision it induces. The cost vectors keeping a decision optimal form a polyhedral cone, unbounded whenever it contains a nonzero vector. Much of a decision-focused predictor's error can therefore reflect freedom within that region rather than a cost its decisions require. CPR reclaims this freedom after training with a single convex program. On the LP correction instances, it keeps every base solution optimal and, under uniqueness and $\alpha<1$, preserves returned decisions and regret exactly. \rev{With cones built from LP relaxations, as on knapsack and energy scheduling, regret stayed nearly unchanged empirically.}

In our experiments every decision-focused predictor reduced its prediction error while its regret stayed essentially unchanged, \rev{and CPR performed much better than existing approaches that add a prediction loss to the training objective or adjust the gradients of the two objectives with a multi-task method.} \rev{When the downstream problem changed, predictors trained for decision quality degraded sharply, whereas after correction they matched or improved on the accuracy reference without retraining.}

\section*{\rev{Acknowledgments}}
\rev{This work was supported by the National Research Foundation of Korea (NRF) grant funded by the Korea government (MSIT) (No.~RS-2025-24803208) and the Institute of Information \& Communications Technology Planning \& Evaluation (IITP) grant funded by the Korea government (MSIT) (No.~RS-2020-II201336, Artificial Intelligence Graduate School Program (UNIST)).}

\bibliography{aaai2027}
%

\appendix

\makeatletter
\setlength{\@dblfptop}{0pt}
\setlength{\@dblfpsep}{14pt}
\setlength{\@dblfpbot}{0pt plus 1fil}
\setlength{\@fptop}{0pt}
\setlength{\@fpsep}{14pt}
\setlength{\@fpbot}{0pt plus 1fil}
\makeatother

\section*{\LARGE Appendix}

\section{Proofs}
\label{app:proofs}

\subsection{Proof of Proposition~\ref{prop:regret-irreducible}}
\label{app:proof-regret-bound}

\begin{proof}
Since $\mathcal K_i$ is closed, $M_{\mathrm{irr},i}=0$ if and only if $c_i\in\mathcal K_i$, which by Eq.~\eqref{eq:optimality-cone} means $\bar z_i\in\mathcal Z^\star(c_i)$, that is $\mathcal R(\hat c_i^0;c_i)=0$.

Assume now $\mathcal R(\hat c_i^0;c_i)>0$, so $\bar z_i\neq z_i^\star$. Taking $z=z_i^\star$ in Eq.~\eqref{eq:optimality-cone}, $\mathcal K_i\subseteq H_i$ for the halfspace $H_i=\{\tilde c\mid\tilde c^\top(z_i^\star-\bar z_i)\geq0\}$, which $c_i$ violates since $c_i^\top(\bar z_i-z_i^\star)=\mathcal R(\hat c_i^0;c_i)>0$. Hence
\begin{equation}
\operatorname{dist}(c_i,\mathcal K_i)\geq\operatorname{dist}(c_i,H_i)
=\frac{\mathcal R(\hat c_i^0;c_i)}{\|\bar z_i-z_i^\star\|_2},
\end{equation}
and squaring, multiplying by $1/2$, and bounding $\|\bar z_i-z_i^\star\|_2\leq D_{\mathcal Z}$ gives Eq.~\eqref{eq:regret-lower-bound}.
\end{proof}

\subsection{Proof of Proposition~\ref{prop:hybrid-gap}}
\label{app:proof-scalarization}

\begin{proof}
Fix $\gamma\geq0$ and pick $\delta>0$ with $2\gamma\delta<1$.

Let $\mathcal Z=\{z\in\mathbb R_+^2\colon z_1+z_2=1\}$, with vertices $e_1$ and $e_2$, so a cost vector selects the vertex on which it is smaller, uniquely whenever the two values differ. Take $n=3$ with labels $c_1=e_2$ and $c_2=c_3=e_1$, and let the base predictor be affine with zero weights and bias $\delta e_2$, so $\hat c_i^0=\delta e_2$ on every context. Every base decision is $e_1$, giving regrets $(0,1,1)$ and mean regret $\tfrac23$.

Update the bias to $-\delta e_2$. Every decision becomes $e_2$, so the regrets become $(1,0,0)$ and the mean regret falls to $\tfrac13$. The prediction loss is unchanged on instances $2$ and $3$, since $\|\pm\delta e_2-e_1\|_2^2=1+\delta^2$, and rises by $2\delta$ on instance $1$. The objective in Eq.~\eqref{eq:scalarized-objective} therefore changes by $\tfrac{2\gamma\delta}{3}-\tfrac13<0$ while the regret of instance $1$ strictly increases.
\end{proof}

\subsection{Proof of Theorem~\ref{thm:cpr-guarantees}}
\label{app:proof-cpr}

\begin{proof}
The objective is a sum of squared affine functions of $\Theta$, and each constraint is the preimage of the polyhedral convex cone $\mathcal K_i$ under an affine map, so Problem~\eqref{eq:cpr-program} is a convex quadratic program. At $\Theta_0$ the $i$th residual is $\alpha\hat c_i^0\in\mathcal K_i$, so $\Theta_0$ is feasible and comparing optimal values at $\Theta^\star$ and $\Theta_0$, then dropping the nonnegative ridge term, gives the first claim of Eq.~\eqref{eq:cpr-guarantees}.

Since $(1-\alpha)\hat c_i^0\in\mathcal K_i$ and $\mathcal K_i$ is closed under addition, $\mathcal A_i^\alpha\subseteq\mathcal K_i$, so any feasible $\Theta$ has $\Theta\tilde\phi_i\in\mathcal K_i$, which is the second claim.

Assume $\mathcal Z^\star(\hat c_i^0)=\{\bar z_i\}$ and $\alpha<1$, and write a feasible prediction as $c'=(1-\alpha)\hat c_i^0+k$ with $k\in\mathcal K_i$. For $z\neq\bar z_i$,
\begin{equation}
(c')^\top(z-\bar z_i)
=(1-\alpha)(\hat c_i^0)^\top(z-\bar z_i)+k^\top(z-\bar z_i)>0,
\end{equation}
the first term positive by uniqueness and $1-\alpha>0$, the second nonnegative. Hence $\mathcal Z^\star(c')=\{\bar z_i\}$, giving Eq.~\eqref{eq:cpr-decision-guarantee}. Finally $\lambda>0$ makes the objective strongly convex on a convex feasible set.
\end{proof}

\subsection{\rev{Regret Invariance over the Feasible Set}}
\label{app:proof-regret-invariance}

\rev{Suppose every base solution is unique and $\alpha<1$.} The uniqueness argument in the proof of Theorem~\ref{thm:cpr-guarantees} applies at every point of $\mathcal A_i^\alpha$, not only at the optimizer, so every feasible $\Theta$ returns $\bar z_i$ and therefore the base regret\rev{, that is, $\mathcal R(\Theta\tilde\phi_i;c_i)=\mathcal R(\hat c_i^0;c_i)$ for $i=1,\ldots,n$.}

\subsection{Proof of Proposition~\ref{prop:constraint-generation}}
\label{app:proof-optimality-cuts}

\begin{proof}
Each cut is an instance of Eq.~\eqref{eq:optimality-cut} and is valid for $\mathcal A_i^\alpha$, so every round is a relaxation of Problem~\eqref{eq:cpr-program}.

If a full separation pass finds no violation, then for each $i$ the separating vertex $\tilde z_i$ satisfies $\hat c_{\alpha,i}(\Theta^t)^\top(\tilde z_i-\bar z_i)\leq0$ by optimality and $\geq0$ by the absence of a violation at $\epsilon=0$. Hence $\bar z_i$ is optimal and $\hat c_i(\Theta^t)\in\mathcal A_i^\alpha$, so $\Theta^t$ is feasible for Problem~\eqref{eq:cpr-program}. Being also a relaxation optimum, it is globally optimal.

In every nonterminal round separation returns a violated vertex cut, which the current exact solution satisfies for all retained cuts, so its instance-vertex pair is new. There are at most $n|\operatorname{vert}(\mathcal Z)|$ such pairs.
\end{proof}

\section{Additional Guarantees and Extensions}
\label{app:extensions}

\subsection{Out-of-Sample Regret Bound}
\label{app:oos-bound}

Let $\hat z=z^\star(\hat c)$. Optimality of $\hat z$ under $\hat c$ gives $\hat c^\top\hat z\leq\hat c^\top z^\star(c)$, so $\mathcal R(\hat c;c)\leq(c-\hat c)^\top(\hat z-z^\star(c))$, and Cauchy--Schwarz with $\|\hat z-z^\star(c)\|_2\leq D_{\mathcal Z}$ gives
\begin{equation}
\mathcal R(\hat c;c)
\leq
D_{\mathcal Z}\|\hat c-c\|_2.
\label{eq:transfer-bound}
\end{equation}
This holds for any prediction, so it caps the regret of an unseen instance in terms of its prediction error but does not imply that recovery reduces realized regret.

\subsection{Anchor Relaxation}
\label{app:anchor-theory}

Containment and the preservation of uniqueness are established in the proof of Theorem~\ref{thm:cpr-guarantees}. We establish nesting here and then quantify the margin.

For $\alpha_1\leq\alpha_2$ write $(1-\alpha_1)=(1-\alpha_2)+(\alpha_2-\alpha_1)$. Since $\hat c_i^0\in\mathcal K_i$ and $\mathcal K_i$ is a cone closed under addition, $(\alpha_2-\alpha_1)\hat c_i^0\in\mathcal K_i$ and hence $\mathcal A_i^{\alpha_1}\subseteq\mathcal A_i^{\alpha_2}$. The feasible set of Problem~\eqref{eq:cpr-program} therefore grows with $\alpha$ and its optimal value is nonincreasing, which the prediction errors of Table~\ref{tab:anchor} follow on both tasks.

A tighter anchor buys margin. Let $V$ be the vertex set of $\mathcal Z$ and suppose $\mathcal Z^\star(\hat c_i^0)=\{\bar z_i\}$, so that $\mu_i=\min_{v\in V,\,v\neq\bar z_i}(\hat c_i^0)^\top(v-\bar z_i)>0$. Writing $c\in\mathcal A_i^\alpha$ as $c=(1-\alpha)\hat c_i^0+k$ with $k\in\mathcal K_i$ and using $k^\top(v-\bar z_i)\geq0$,
\begin{equation}
c^\top(v-\bar z_i)\ \geq\ (1-\alpha)\,\mu_i ,
\qquad v\in V,\ v\neq\bar z_i .
\label{eq:margin}
\end{equation}
Feasibility therefore certifies not only that $\bar z_i$ remains optimal but that it beats every other vertex by a margin proportional to $1-\alpha$, which vanishes at $\alpha=1$. The margin covers the correction instances only, since an unseen prediction is subject to no constraint, and how it transfers is measured in Appendix~\ref{app:anchor}.

\subsection{Integer Optimization}
\label{app:integer}

If the linear formulation has an integral feasible region, its optimality cones are exact for the discrete problem. \rev{If the base optimum is unique and $\alpha<1$, Theorem~\ref{thm:cpr-guarantees} also preserves the returned decision on each correction instance. On shortest path, CPR preserved every base decision on the correction set across all methods and degrees at the default $\alpha=0.9$. Table~\ref{tab:agreement} reports correction and test agreement separately at degree~8.}

Otherwise a cone built from a linear relaxation certifies the optimizer of that relaxation rather than the integer solution, so Theorem~\ref{thm:cpr-guarantees} bounds nothing about the vector the solver returns. Knapsack and energy scheduling are both such cases, and whether preserving a relaxed optimizer suffices is then an empirical question. Table~\ref{tab:indist} and Table~\ref{tab:energy} answer it for regret, which correction leaves within its seed-to-seed spread on both problems. \rev{Table~\ref{tab:agreement} reports agreement between binary decisions on knapsack. For energy scheduling, Appendix~\ref{app:sample-efficiency} compares the energy profiles of the returned schedules.}

\subsection{Computational Details}
\label{app:computational}

\paragraph{Full-QP Reference Formulation.}
Let $\mathcal I_i=\{j\mid G_j\bar z_i=h_j\}$ contain the inequalities active at the base decision. Linear-program optimality gives~\cite{boyd2004convex}
\begin{equation}
\mathcal K_i
=
\left\{
A^\top\nu_i-G_{\mathcal I_i}^\top\mu_i
\ \middle|\
\nu_i\in\mathbb R^p,\
\mu_i\in\mathbb R_+^{|\mathcal I_i|}
\right\},
\label{eq:cone-generators}
\end{equation}
and substituting this into the anchored constraints yields a sparse QP in $(\Theta,\nu_i,\mu_i)$ with $m(d+1)+\sum_i(p+|\mathcal I_i|)$ variables, whose multiplier blocks couple only through $\Theta$. Active rows are detected from their slacks rather than from a dual solution or simplex basis, which matters at degenerate vertices where several multiplier representations generate the same cone. Since Problem~\eqref{eq:cpr-program} places no curvature on the multiplier blocks, we solve this formulation both literally and with a small ridge on those blocks alone.

\paragraph{Cut-Set Correctness.}
Each cut set relaxes Problem~\eqref{eq:cpr-program}, so its optimal value is a lower bound. When a full separation pass finds no violated inequality, the current predictions lie in their anchored regions and are feasible for the full problem, so the current objective equals the full optimum. Pruned cuts are covered by subsequent separation and do not affect this.

\paragraph{Tolerances.}
Both tolerances of Algorithm~\ref{alg:cpr} derive from a single solver accuracy $\varepsilon_{\mathrm{qp}}=10^{-6}$. Separation is tested relatively rather than against a bare constant, which keeps the criterion scale-free across degrees whose cost magnitudes differ by orders of magnitude. Instance $i$ generates a cut only when
\begin{equation}
\hat c_{\alpha,i}(\Theta)^\top(\bar z_i-\tilde z_i)
\;>\;
\varepsilon_{\mathrm{qp}}
\bigl(1+\max\{|v_{\mathrm{base}}|,|v_{\mathrm{cand}}|\}\bigr),
\label{eq:sep-tolerance}
\end{equation}
where $v_{\mathrm{base}}$ and $v_{\mathrm{cand}}$ are the anchor-adjusted objective values of $\bar z_i$ and $\tilde z_i$. Each cut is rescaled by $\max\{1,\|\text{row}\|_\infty,|\text{rhs}|\}$ so that the pruning tolerance $\tau=10^{-7}$ means the same thing on every row. All runs terminate on $\Delta\mathcal W=\varnothing$ rather than on the round cap.

\section{Experimental Details}
\label{app:experiments}

All shortest-path and knapsack runs use a single NVIDIA RTX A5000 GPU with an Intel Xeon Silver 4210R CPU, and all energy runs a single NVIDIA RTX 4090 with an AMD Ryzen 9 7950X3D. \rev{The code and experimental configurations are available in the repository linked below the abstract.}

\subsection{Optimization Problems}
\label{app:problems}

\paragraph{Shortest Path.}
A directed $5\times5$ grid graph $G=(V,E)$ with arcs directed rightward and downward, so $|V|=25$ and $m=|E|=40$, with source $s=(0,0)$, target $t=(4,4)$, and demand vector $b$ satisfying $b_s=-1$, $b_t=1$, and $b_v=0$ otherwise:
\begin{equation}
\begin{aligned}
\min_{z}\quad & \sum_{(u,v)\in E} c_{uv}z_{uv}\\
\mathrm{s.t.}\quad & \sum_{u:(u,v)\in E} z_{uv}-\sum_{u:(v,u)\in E} z_{vu}=b_v,
\quad \forall v\in V\\
& 0\leq z_{uv}\leq 1, \quad \forall (u,v)\in E .
\end{aligned}
\label{eq:sp-lp}
\end{equation}

\paragraph{Knapsack.}
A five-dimensional binary knapsack with $m=100$ items,
\begin{equation}
\begin{aligned}
\max_{z}\quad & v^\top z\\
\mathrm{s.t.}\quad & Wz\leq b,\qquad z\in\{0,1\}^{m},
\end{aligned}
\label{eq:ks-ip}
\end{equation}
where $W\in\{1,\dots,10\}^{5\times m}$ is drawn once per seed and shared across degrees and methods, and $b_k=\rho\sum_jW_{kj}$ with $\rho=0.5$. A predicted value vector enters Eq.~\eqref{eq:pto} as $\hat c=-\hat y$. Cones are built from the LP relaxation $0\leq z\leq1$ of Eq.~\eqref{eq:ks-ip}, while decisions and regret come from Eq.~\eqref{eq:ks-ip} itself.

\paragraph{Energy-Cost Aware Scheduling.}
We use the energy-aware machine scheduling problem from \citet{mandi2022decision}. A day is $n_T=48$ half-hour slots ($q=30$ minutes), and $n_M=3$ machines with one resource type run $n_J$ non-preemptive tasks, $n_J=10$ on Energy-1 and $15$ on Energy-2. Task $j$ has duration $D_j\in[3,30]$, earliest start $E_j$, latest end $L_j$ with $[E_j,L_j]$ between $10$ and $48$ slots wide, power $P_j$, and resource usage $U_j$, and machine $k$ has capacity $\mathrm{MC}_k$. Let $\mathcal S_j=\{E_j,\dots,L_j-D_j\}$ be the starts that respect both time windows, let $x_{jkt}=1$ if task $j$ starts on machine $k$ at slot $t\in\mathcal S_j$, and let
\begin{equation}
a_{jkt}(x)=\!\!\!\sum_{\substack{t'\in\mathcal S_j\\ t-D_j<t'\leq t}}\!\!\! x_{jkt'}
\label{eq:energy-active}
\end{equation}
indicate that task $j$ occupies machine $k$ in slot $t$. The schedule solves
\begin{equation}
\begin{aligned}
\min_{x}\quad & \sum_{j,k}\sum_{t\in\mathcal S_j}(Ty)_{jkt}\,x_{jkt}\\
\mathrm{s.t.}\quad & \sum_{k}\sum_{t\in\mathcal S_j}x_{jkt}=1, \quad\forall j\\
& \sum_{j}U_j\,a_{jkt}(x)\ \leq\ \mathrm{MC}_k, \quad\forall k,\ t\\
& x_{jkt}\in\{0,1\},
\end{aligned}
\label{eq:energy-ip}
\end{equation}
where the price vector $y\in\mathbb R^{n_T}$ enters through the known map
\begin{equation}
(Ty)_{jkt}
=
\frac{q}{60}\,P_j\sum_{s=0}^{D_j-1}y_{t+s} .
\label{eq:energy-map}
\end{equation}
Prices are therefore not the cost vector but its preimage under $T$, which is the case treated in Appendix~\ref{app:linear-objective}. The task set is fixed across days, so only the price vector $y$ varies. Eq.~\eqref{eq:energy-ip} charges task energy only, and the server-state variant of Appendix~\ref{app:protocols} is used at evaluation only.

\subsection{Data}
\label{app:cost}

\paragraph{Synthetic Benchmarks.}
Features are drawn as $x_i\sim\mathcal N(0,I_p)$ with $p=5$, and costs follow the polynomial model of~\citet{elmachtoub2022smart} as implemented in PyEPO~\cite{tang2022pyepo},
\begin{equation}
c_{ij}
=
\frac{1}{3.5^{d}}
\left[
\left(
\frac{1}{\sqrt p}(Bx_i)_j+3
\right)^{d}
+1
\right]\varepsilon_{ij},
\quad
v_{ij}=\lceil 5\,c_{ij}\rceil,
\label{eq:cost-generation}
\end{equation}
where $B\in\{0,1\}^{m\times p}$ has independent Bernoulli$(1/2)$ entries, $\varepsilon_{ij}\sim\mathcal U(1-w,1+w)$, and $d\in\{2,4,6,8\}$ is the polynomial degree. Shortest path uses the arc cost $c_{ij}$ and knapsack the integer item value $v_{ij}$. We generate $1{,}000$ training, $500$ validation, and $500$ test instances at the noiseless setting $w=0$, so $\varepsilon_{ij}=1$, and Appendix~\ref{app:cost-noise} perturbs $w$ at evaluation only. A seed sets $B$ as well as the sample, and every method and ablation arm shares the data within a seed.

\paragraph{Energy Prices.}
Prices are the Irish Single Electricity Market Operator (SEMO) data used by \citet{mandi2022decision}, covering $792$ days from 1 November 2011 to 31 December 2013. The prediction target is the ex-post system marginal price in EUR/MWh, and the eight features are the holiday flag, day of week, week of year, month, forecast wind production, forecast system load, day-ahead price, and CO$_2$ intensity. Following the preprocessing of that benchmark, zero CO$_2$ intensity is treated as missing and interpolated, and any day with a missing retained field is dropped in full, leaving $789$ days. \rev{We standardize the inputs using the first $70\%$ of days in chronological order. A random permutation for each seed then assigns $552$ days to training, $100$ to validation, and $137$ to testing. Target prices remain unscaled. A single linear layer shared across all $48$ slots predicts each price from the eight features of that slot, with no lookback window.}

\rev{Since some validation and test inputs contribute to the scaling statistics in this protocol, we repeated the SPO+ experiment over 5 seeds with a fixed chronological split of the same sizes. We fitted the scaler on the training days alone and applied it unchanged to validation and test days. CPR reduced mean test MSE from $3922$ to $870$ on \mbox{Energy-1} and from $4978$ to $890$ on \mbox{Energy-2}. Regret changed from $2.1762\%$ to $2.1760\%$ and from $2.2950\%$ to $2.2946\%$, respectively. \mbox{Under this chronological split}, CPR reduced test MSE by approximately $80\%$ on both instances \mbox{with little change in regret.}}

\subsection{Training Protocol}
\label{app:training}

\paragraph{Synthetic Benchmarks.}
All six predictors are linear and share the data split, optimizer, and stopping rule, so the loss is the only difference between them. Training uses Adam at learning rate $10^{-2}$ with batch size $32$ and stops when validation performance fails to improve by $1\%$ over three consecutive evaluations. SPO+, DBB, and PFYL are the PyEPO implementations~\cite{tang2022pyepo}, and PEAR and LAVA the implementations of \citet{lee2026pear} and \citet{berden2025solver}, all at their recommended settings. Every base is trained as pure DFL, with the additive prediction-loss term that some of these trainers expose set to zero. Reported values are means and standard deviations over seeds $\{0,1,2,3,4\}$.

\paragraph{Energy Scheduling.}
We follow the protocol of \citet{mandi2022decision} without modification. PFYL, PEAR, and LAVA are not among the losses that benchmark compares, so their rates are instead selected on validation regret with test data never read, and the additive prediction-loss term is set to zero as above. The MSE baseline is the one exception, since its epoch budget is too small to converge. For that model alone we extend the number of epochs and select the checkpoint on validation MSE.

\subsection{Correction Setup}
\label{app:correction}

CPR updates the affine prediction head with the representation frozen, at $\alpha=0.9$ and $\lambda=10^{-3}$ except where the ablations vary them. On the synthetic tasks the bases are linear, so $\phi_i=\tilde x_i$ and CPR corrects the whole predictor. On energy the correction set is $n=276$ days, half the training split. Base decisions and separation are solved with Gurobi and each round of Eq.~\eqref{eq:cpr-program} with OSQP.

Correction instances come from the training split unless stated otherwise. This does not weaken Theorem~\ref{thm:cpr-guarantees}, since the cone constraints are built from $\bar z_i$ and $\hat c_i^0$ alone and the labels enter only the objective.

\subsection{Additional Metrics}
\label{app:metrics}

Decision agreement is the fraction of instances on which the corrected head returns exactly the base decision under the same solver. We report it on the correction set, where Theorem~\ref{thm:cpr-guarantees} applies, and on a $200$-instance test subsample, where it does not. It is enforced nowhere in Eq.~\eqref{eq:cpr-program}, and a tie between alternative optima counts as a disagreement.

Ablations aggregate per cell rather than by pooling, a cell being one triple of base method, degree, and seed. With $M_0^{(i)}, M_\star^{(i)}$ and $R_0^{(i)}, R_\star^{(i)}$ the test MSE and normalized regret of cell $i$ before and after correction, we report
\begin{equation}
\begin{aligned}
\mathrm{Rec.}&=\frac{1}{N}\sum_{i=1}^{N}
\frac{M_0^{(i)}-M_\star^{(i)}}{M_0^{(i)}},\\
\Delta\mathrm{Reg.}&=\frac{1}{N}\sum_{i=1}^{N}
\left(R_\star^{(i)}-R_0^{(i)}\right),
\end{aligned}
\label{eq:mse-recovery}
\end{equation}
in percent and in percentage points.

\subsection{Downstream Problem Shifts}
\label{app:protocols}

Under both shifts the predictor and the correction are fitted once on the original problem and never refitted. Only the optimizer changes, so Theorem~\ref{thm:cpr-guarantees} does not apply.

\paragraph{Shortest Path.}
The grid is reoriented so that arcs point rightward and upward, and $b$ places the unit of supply at the bottom-left node $(4,0)$ and the unit of demand at the top-right node $(0,4)$. The arc indexing is unchanged, so a prediction transfers position by position.

\paragraph{Energy.}
Eq.~\eqref{eq:energy-ip} is replaced by the full model, which tracks machine state. Let $v_{kt}$ indicate that machine $k$ is on in slot $t$, $u_{kt}$ that it starts up at $t$, and $d_{kt}$ that it shuts down after $t$, let $I_k$ be the idle power and $S_k^{\mathrm{up}}, S_k^{\mathrm{dn}}$ the switching costs, and let $\kappa=\tfrac{q}{60}\cdot\tfrac{1}{1000}$ convert energy to MWh, which is a global scale in Eq.~\eqref{eq:energy-map} but not here, where the switching costs are additive. With $a_{jkt}(x)$ as in Eq.~\eqref{eq:energy-active},
\begin{equation}
\begin{aligned}
\min_{x,v,u,d}\quad
& \kappa\sum_{t}y_t\Big[\sum_{j,k}P_j\,a_{jkt}(x)+\rho\sum_{k}I_k v_{kt}\Big]\\
&\quad+\sum_{k,t}\bigl(S_k^{\mathrm{up}}u_{kt}+S_k^{\mathrm{dn}}d_{kt}\bigr)\\
\mathrm{s.t.}\quad
& \sum_{k}\sum_{t\in\mathcal S_j}x_{jkt}=1, \quad\forall j\\
& \sum_{j}U_j\,a_{jkt}(x)\ \leq\ \mathrm{MC}_k\,v_{kt}, \quad\forall k,\ t\\
& v_{k0}=u_{k0},\qquad d_{k,n_T-1}=v_{k,n_T-1}, \quad\forall k\\
& v_{kt}-v_{k,t-1}=u_{kt}-d_{k,t-1}, \quad\forall k,\ t\geq1\\
& u_{kt}+d_{k,t-1}\leq1, \quad\forall k,\ t\geq1\\
& x,v,u,d\ \text{binary} .
\end{aligned}
\label{eq:shift-objective}
\end{equation}
Capacity now activates the machine, so a slot in which any task runs also incurs idle power and, through $u$ and $d$, a switching cost. We evaluate at $\rho=0.5$, which scales the idle-power term only.

\subsection{Anchor Relaxation Ablation}
\label{app:ablations}
\label{app:anchor}

We sweep $\alpha\in\{0.3,0.6,0.9,1.0\}$ at degree 8 on both synthetic tasks, reusing the frozen base checkpoints and holding everything else at the values of Appendix~\ref{app:correction}. Table~\ref{tab:anchor} reports regret and prediction error for one base predictor, and Table~\ref{tab:agreement} the decision agreement averaged over all six.

\begin{table}[htbp]
\centering
\footnotesize
\setlength{\tabcolsep}{2pt}
\caption{Anchor relaxation $\alpha$ for SPO+ at degree 8. Normalized regret (\%, $\downarrow$) and test MSE ($\downarrow$), mean $\pm$ std over 5 seeds. The first row is the uncorrected base and $\dagger$ marks the value used elsewhere.}
\label{tab:anchor}
\begin{tabular}{lcccc}
\toprule
& \multicolumn{2}{c}{Shortest Path} & \multicolumn{2}{c}{Knapsack} \\
\cmidrule(lr){2-3}\cmidrule(lr){4-5}
$\alpha$ & Reg.(\%) & MSE & Reg.(\%) & MSE \\
\midrule
\textit{base} & 4.402{\color{sdgray}\,$\pm$\,1.927} & 8.58{\color{sdgray}\,$\pm$\,0.80} & 0.773{\color{sdgray}\,$\pm$\,0.087} & 146.16{\color{sdgray}\,$\pm$\,26.25} \\
\addlinespace[2pt]
0.3 & 4.402{\color{sdgray}\,$\pm$\,1.927} & 4.61{\color{sdgray}\,$\pm$\,0.73} & 0.776{\color{sdgray}\,$\pm$\,0.091} & 139.72{\color{sdgray}\,$\pm$\,24.87} \\
0.6 & 4.385{\color{sdgray}\,$\pm$\,1.994} & 4.38{\color{sdgray}\,$\pm$\,0.83} & 0.775{\color{sdgray}\,$\pm$\,0.089} & 138.95{\color{sdgray}\,$\pm$\,24.77} \\
0.9$^{\dagger}$ & 4.768{\color{sdgray}\,$\pm$\,1.918} & 4.36{\color{sdgray}\,$\pm$\,0.84} & 0.779{\color{sdgray}\,$\pm$\,0.089} & 138.22{\color{sdgray}\,$\pm$\,24.68} \\
1.0 & 4.780{\color{sdgray}\,$\pm$\,1.963} & 4.35{\color{sdgray}\,$\pm$\,0.84} & 0.778{\color{sdgray}\,$\pm$\,0.089} & 137.99{\color{sdgray}\,$\pm$\,24.65} \\
\bottomrule
\end{tabular}
\end{table}

\begin{table}[htbp]
\centering
\footnotesize
\setlength{\tabcolsep}{2pt}
\caption{Decision agreement under the anchor sweep at degree 8, mean over six bases and 5 seeds ($N=30$). \emph{Correction} is measured on the correction set and \emph{Test} on a 200-instance held-out sample.}
\label{tab:agreement}
\begin{tabular}{lcccc}
\toprule
& \multicolumn{2}{c}{Shortest Path} & \multicolumn{2}{c}{Knapsack} \\
\cmidrule(lr){2-3}\cmidrule(lr){4-5}
$\alpha$ & Correction & Test & Correction & Test \\
\midrule
0.3 & 1.000{\color{sdgray}\,$\pm$\,0.000} & 0.968{\color{sdgray}\,$\pm$\,0.031} & 0.895{\color{sdgray}\,$\pm$\,0.033} & 0.879{\color{sdgray}\,$\pm$\,0.027} \\
0.6 & 1.000{\color{sdgray}\,$\pm$\,0.000} & 0.958{\color{sdgray}\,$\pm$\,0.032} & 0.874{\color{sdgray}\,$\pm$\,0.029} & 0.847{\color{sdgray}\,$\pm$\,0.025} \\
0.9$^{\dagger}$ & 1.000{\color{sdgray}\,$\pm$\,0.000} & 0.935{\color{sdgray}\,$\pm$\,0.024} & 0.850{\color{sdgray}\,$\pm$\,0.024} & 0.825{\color{sdgray}\,$\pm$\,0.027} \\
1.0 & 0.965{\color{sdgray}\,$\pm$\,0.013} & 0.926{\color{sdgray}\,$\pm$\,0.025} & 0.831{\color{sdgray}\,$\pm$\,0.024} & 0.816{\color{sdgray}\,$\pm$\,0.031} \\
\bottomrule
\end{tabular}
\end{table}

Recovery barely depends on $\alpha$. The corrected error moves only from $4.61$ to $4.35$ on shortest path and from $139.72$ to $137.99$ on knapsack, against bases of $8.58$ and $146.16$.

What $\alpha$ controls is transfer. Theorem~\ref{thm:cpr-guarantees} holds on the correction instances for every $\alpha<1$ with a margin proportional to $1-\alpha$, and Table~\ref{tab:agreement} shows that boundary directly. Shortest-path correction agreement is exactly $1$ for $\alpha<1$ and breaks at $\alpha=1$, and test agreement decays monotonically in $\alpha$ on both tasks. The knapsack correction column never reaches $1$, for the reason in Appendix~\ref{app:integer}.

\begin{table}[!b]
\centering
\footnotesize
\setlength{\tabcolsep}{4pt}
\caption{Empirical convergence of optimality cuts, mean $\pm$ std over 5 seeds. The last column is the largest terminal cone violation across seeds.}
\label{tab:cut-convergence}
\begin{tabular}{cccc}
\toprule
$n$ & Rounds & Cuts & Max violation \\
\midrule
25  & $6.2\pm1.1$ & $54.0\pm14.1$  & $1.2{\times}10^{-8}$ \\
50  & $6.0\pm1.4$ & $91.4\pm27.6$  & $4.8{\times}10^{-8}$ \\
100 & $6.2\pm1.1$ & $156.0\pm39.8$ & $4.6{\times}10^{-8}$ \\
250 & $6.6\pm0.9$ & $313.2\pm61.9$ & $1.1{\times}10^{-7}$ \\
500 & $5.8\pm0.4$ & $556.4\pm97.9$ & $4.0{\times}10^{-15}$ \\
\bottomrule
\end{tabular}
\end{table}

\begin{table*}[!t]
\centering
\footnotesize
\setlength{\tabcolsep}{4pt}
\caption{Correction-set size, mean $\pm$ std over methods and 5 seeds ($N=30$ for LP; $N=25$ for energy). Rec. is MSE recovery (\%), $\Delta$Reg. is CPR-minus-base regret (pp), and Agr. compares test decisions (energy profiles for scheduling).}
\label{tab:correction-size}
\begin{tabular}{ccccccc}
\toprule
& \multicolumn{3}{c}{Shortest Path} & \multicolumn{3}{c}{Knapsack} \\
\cmidrule(lr){2-4}\cmidrule(lr){5-7}
$n$ & Rec. & $\Delta$Reg. & Agr. & Rec. & $\Delta$Reg. & Agr. \\
\midrule
100  & 28.44{\color{sdgray}\,$\pm$\,24.71} & $+2.926${\color{sdgray}\,$\pm$\,2.818} & 0.691{\color{sdgray}\,$\pm$\,0.047} & 14.88{\color{sdgray}\,$\pm$\,14.07} & $+0.171${\color{sdgray}\,$\pm$\,0.126} & 0.133{\color{sdgray}\,$\pm$\,0.047} \\
250  & 32.94{\color{sdgray}\,$\pm$\,22.05} & $+0.154${\color{sdgray}\,$\pm$\,2.713} & 0.824{\color{sdgray}\,$\pm$\,0.049} & 14.56{\color{sdgray}\,$\pm$\,7.63} & $+0.002${\color{sdgray}\,$\pm$\,0.070} & 0.429{\color{sdgray}\,$\pm$\,0.043} \\
500  & 34.14{\color{sdgray}\,$\pm$\,21.34} & $-0.095${\color{sdgray}\,$\pm$\,2.423} & 0.889{\color{sdgray}\,$\pm$\,0.036} & 12.79{\color{sdgray}\,$\pm$\,7.29} & $-0.003${\color{sdgray}\,$\pm$\,0.037} & 0.664{\color{sdgray}\,$\pm$\,0.043} \\
1000 & 34.69{\color{sdgray}\,$\pm$\,20.84} & $-0.043${\color{sdgray}\,$\pm$\,0.891} & 0.935{\color{sdgray}\,$\pm$\,0.024} & 11.63{\color{sdgray}\,$\pm$\,7.09} & $-0.009${\color{sdgray}\,$\pm$\,0.032} & 0.825{\color{sdgray}\,$\pm$\,0.027} \\
\midrule
& \multicolumn{3}{c}{Energy-1} & \multicolumn{3}{c}{Energy-2} \\
\cmidrule(lr){2-4}\cmidrule(lr){5-7}
$n$ & Rec. & $\Delta$Reg. & Agr. & Rec. & $\Delta$Reg. & Agr. \\
\midrule
55  & 83.99{\color{sdgray}\,$\pm$\,2.50} & $+0.000${\color{sdgray}\,$\pm$\,0.029} & 0.952{\color{sdgray}\,$\pm$\,0.030} & 84.65{\color{sdgray}\,$\pm$\,2.17} & $-0.001${\color{sdgray}\,$\pm$\,0.018} & 0.920{\color{sdgray}\,$\pm$\,0.042} \\
138 & 84.25{\color{sdgray}\,$\pm$\,2.46} & $-0.006${\color{sdgray}\,$\pm$\,0.020} & 0.983{\color{sdgray}\,$\pm$\,0.010} & 84.96{\color{sdgray}\,$\pm$\,2.07} & $-0.001${\color{sdgray}\,$\pm$\,0.008} & 0.962{\color{sdgray}\,$\pm$\,0.025} \\
276 & 84.24{\color{sdgray}\,$\pm$\,2.46} & $-0.005${\color{sdgray}\,$\pm$\,0.020} & 0.987{\color{sdgray}\,$\pm$\,0.013} & 84.96{\color{sdgray}\,$\pm$\,2.07} & $-0.000${\color{sdgray}\,$\pm$\,0.005} & 0.965{\color{sdgray}\,$\pm$\,0.022} \\
\bottomrule
\end{tabular}
\end{table*}

\section{Linearly Parameterized Objective in Energy Scheduling}
\label{app:linear-objective}
\label{app:objective-map}

In energy-cost aware scheduling, \rev{the predicted prices} $y$ are not themselves the downstream cost vector, since the optimizer uses objective coefficients $Ty$ from Eq.~\eqref{eq:energy-map}. CPR accommodates this structure without expanding the prediction target to the larger space of scheduling coefficients.

For correction instance $i$, let $\hat y_i^0=\Theta_0\tilde\phi_i$ and $\bar z_i=z^\star(T\hat y_i^0)$, and let $\mathcal K_i=\mathcal K(\bar z_i)$ be the optimality cone of the scheduling problem. Its pullback to the price space is $\mathcal K_i^T=\{y\mid Ty\in\mathcal K_i\}$, and the anchored constraint becomes
\begin{equation}
T\!\left(\Theta\tilde\phi_i-(1-\alpha)\hat y_i^0\right)
\in\mathcal K_i .
\label{eq:mapped-cpr-constraint}
\end{equation}
Problem~\eqref{eq:cpr-program} is otherwise unchanged and its objective continues to measure error in the predicted prices. Because $T\hat y_i^0\in\mathcal K_i$, the base parameters $\Theta_0$ remain feasible and the nonincreasing prediction-error guarantee is preserved. The linear map introduces no additional relaxation, and any qualification for the returned integer schedule instead arises from constructing its optimality cone from the LP relaxation, as discussed in Appendix~\ref{app:integer}.

\section{Additional Experimental Results}
\label{app:additional-results}

\begin{table}[!t]
\centering
\small

\setlength{\tabcolsep}{1.55pt}
\caption{Test costs perturbed at evaluation for SPO+ at degree 8, mean $\pm$ std over 5 seeds. Neither predictor is refitted, so $w$ moves the evaluation alone.}
\label{tab:cost-noise}
\begin{tabular}{llcccc}
\toprule
& & \multicolumn{2}{c}{Shortest Path} & \multicolumn{2}{c}{Knapsack} \\
\cmidrule(lr){3-4}\cmidrule(lr){5-6}
$w$ & & Reg.(\%) & MSE & Reg.(\%) & MSE \\
\midrule
\multirow{2}{*}{0.0} & Base & 4.40{\color{sdgray}$\pm$1.93} & 8.58{\color{sdgray}$\pm$0.80} & 0.77{\color{sdgray}$\pm$0.09} & 146.16{\color{sdgray}$\pm$26.25} \\
& \cellcolor{cprrow}\textit{+ CPR} & \cellcolor{cprrow}4.77{\color{sdgray}$\pm$1.92} & \cellcolor{cprrow}4.36{\color{sdgray}$\pm$0.84} & \cellcolor{cprrow}0.78{\color{sdgray}$\pm$0.09} & \cellcolor{cprrow}138.22{\color{sdgray}$\pm$24.68} \\
\addlinespace[2pt]
\multirow{2}{*}{0.1} & Base & 4.60{\color{sdgray}$\pm$1.92} & 8.56{\color{sdgray}$\pm$0.81} & 0.87{\color{sdgray}$\pm$0.09} & 147.79{\color{sdgray}$\pm$26.33} \\
& \cellcolor{cprrow}\textit{+ CPR} & \cellcolor{cprrow}4.96{\color{sdgray}$\pm$1.92} & \cellcolor{cprrow}4.34{\color{sdgray}$\pm$0.83} & \cellcolor{cprrow}0.88{\color{sdgray}$\pm$0.09} & \cellcolor{cprrow}139.83{\color{sdgray}$\pm$24.78} \\
\addlinespace[2pt]
\multirow{2}{*}{0.3} & Base & 6.47{\color{sdgray}$\pm$2.59} & 8.70{\color{sdgray}$\pm$0.70} & 1.32{\color{sdgray}$\pm$0.08} & 151.51{\color{sdgray}$\pm$26.70} \\
& \cellcolor{cprrow}\textit{+ CPR} & \cellcolor{cprrow}6.69{\color{sdgray}$\pm$2.48} & \cellcolor{cprrow}4.49{\color{sdgray}$\pm$0.83} & \cellcolor{cprrow}1.33{\color{sdgray}$\pm$0.09} & \cellcolor{cprrow}143.57{\color{sdgray}$\pm$25.09} \\
\addlinespace[2pt]
\multirow{2}{*}{0.5} & Base & 9.63{\color{sdgray}$\pm$2.04} & 9.17{\color{sdgray}$\pm$0.73} & 2.19{\color{sdgray}$\pm$0.13} & 166.25{\color{sdgray}$\pm$28.43} \\
& \cellcolor{cprrow}\textit{+ CPR} & \cellcolor{cprrow}9.86{\color{sdgray}$\pm$2.63} & \cellcolor{cprrow}4.92{\color{sdgray}$\pm$0.79} & \cellcolor{cprrow}2.21{\color{sdgray}$\pm$0.13} & \cellcolor{cprrow}158.44{\color{sdgray}$\pm$28.05} \\
\bottomrule
\end{tabular}
\end{table}

\begin{table}[!t]
\centering
\footnotesize
\renewcommand{\arraystretch}{1.08}
\setlength{\tabcolsep}{4pt}
\caption{Ablation of the decision-preserving constraints on SPO+, mean $\pm$ std over 5 seeds. \emph{Unconstrained} keeps the prediction objective and the ridge anchor of Eq.~\eqref{eq:cpr-program} and drops its cone constraints. The synthetic tasks use degree 8.}
\label{tab:unconstrained}
\begin{tabular}{llrr}
\toprule
Task & Variant & \multicolumn{1}{c}{Regret (\%)} & \multicolumn{1}{c}{MSE} \\
\midrule
\multirow{3}{*}{Shortest Path}
& SPO+ & 4.40{\color{sdgray}\,$\pm$\,1.93} & 8.58{\color{sdgray}\,$\pm$\,0.80} \\
& \cellcolor{cprrow}\hspace{0.7em}\textit{+ CPR} & \cellcolor{cprrow}4.77{\color{sdgray}\,$\pm$\,1.92} & \cellcolor{cprrow}4.36{\color{sdgray}\,$\pm$\,0.84} \\
& Unconstrained & 16.47{\color{sdgray}\,$\pm$\,3.32} & 4.25{\color{sdgray}\,$\pm$\,0.84} \\
\midrule
\multirow{3}{*}{Knapsack}
& SPO+ & 0.77{\color{sdgray}\,$\pm$\,0.09} & 146.16{\color{sdgray}\,$\pm$\,26.25} \\
& \cellcolor{cprrow}\hspace{0.7em}\textit{+ CPR} & \cellcolor{cprrow}0.78{\color{sdgray}\,$\pm$\,0.09} & \cellcolor{cprrow}138.22{\color{sdgray}\,$\pm$\,24.68} \\
& Unconstrained & 3.64{\color{sdgray}\,$\pm$\,0.20} & 119.19{\color{sdgray}\,$\pm$\,21.00} \\
\midrule
\multirow{3}{*}{Energy-1}
& SPO+ & 1.626{\color{sdgray}\,$\pm$\,0.140} & 4114{\color{sdgray}\,$\pm$\,728} \\
& \cellcolor{cprrow}\hspace{0.7em}\textit{+ CPR} & \cellcolor{cprrow}1.625{\color{sdgray}\,$\pm$\,0.141} & \cellcolor{cprrow}757{\color{sdgray}\,$\pm$\,70} \\
& Unconstrained & 1.743{\color{sdgray}\,$\pm$\,0.166} & 705{\color{sdgray}\,$\pm$\,75} \\
\midrule
\multirow{3}{*}{Energy-2}
& SPO+ & 2.077{\color{sdgray}\,$\pm$\,0.213} & 5906{\color{sdgray}\,$\pm$\,447} \\
& \cellcolor{cprrow}\hspace{0.7em}\textit{+ CPR} & \cellcolor{cprrow}2.078{\color{sdgray}\,$\pm$\,0.211} & \cellcolor{cprrow}749{\color{sdgray}\,$\pm$\,70} \\
& Unconstrained & 2.128{\color{sdgray}\,$\pm$\,0.214} & 705{\color{sdgray}\,$\pm$\,75} \\
\bottomrule
\end{tabular}
\end{table}

\begin{table*}[!t]
\centering
\footnotesize
\setlength{\tabcolsep}{4pt}
\caption{MSE recovery (\%) versus $\lambda$ on both synthetic benchmarks and energy instances, mean over 5 seeds. $\dagger$ marks the default.}
\label{tab:lambda}
\begin{tabular}{lcccccccccc}
\toprule
& \multicolumn{4}{c}{Shortest Path} & \multicolumn{4}{c}{Knapsack} & \multicolumn{2}{c}{Energy} \\
\cmidrule(lr){2-5}\cmidrule(lr){6-9}\cmidrule(lr){10-11}
$\lambda$ & Deg. 2 & Deg. 4 & Deg. 6 & Deg. 8 & Deg. 2 & Deg. 4 & Deg. 6 & Deg. 8 & Energy-1 & Energy-2 \\
\midrule
$10^{-5}$ & 99.62 & 92.06 & 73.54 & 49.53 & 88.82 & 25.99 & 6.97 & 5.42 & 81.30 & 87.21 \\
$10^{-4}$ & 99.62 & 92.06 & 73.54 & 49.53 & 88.84 & 26.01 & 6.97 & 5.43 & 81.30 & 87.21 \\
$10^{-3}$$^{\dagger}$ & 99.62 & 92.06 & 73.54 & 49.53 & 88.83 & 26.01 & 6.97 & 5.43 & 81.30 & 87.21 \\
$10^{-2}$ & 99.61 & 92.06 & 73.54 & 49.54 & 88.82 & 25.99 & 6.97 & 5.43 & 81.30 & 87.21 \\
$10^{-1}$ & 98.77 & 91.29 & 72.96 & 49.20 & 88.14 & 25.79 & 6.95 & 5.43 & 81.30 & 87.21 \\
$10^{0}$ & 74.35 & 68.71 & 55.01 & 37.27 & 68.40 & 21.98 & 6.48 & 4.57 & 81.23 & 87.15 \\
\bottomrule
\end{tabular}
\end{table*}

\begin{table*}[!t]
\centering
\footnotesize
\renewcommand{\arraystretch}{1.2}
\setlength{\tabcolsep}{4pt}
\caption{Alternative training objectives, mean $\pm$ std over 5 seeds. Regret is normalized (\%). Synthetic tasks use degree 8, and CAGrad uses $\gamma=1$ with conflict aversion \rev{$0.4$ on the synthetic tasks and $0.5$ on energy scheduling}.}
\label{tab:alternative-training}
\begin{tabular}{lrrrrrrrr}
\toprule
& \multicolumn{2}{c}{Shortest Path} & \multicolumn{2}{c}{Knapsack}
& \multicolumn{2}{c}{Energy-1} & \multicolumn{2}{c}{Energy-2} \\
\cmidrule(lr){2-3}\cmidrule(lr){4-5}\cmidrule(lr){6-7}\cmidrule(lr){8-9}
Method & \multicolumn{1}{c}{Regret} & \multicolumn{1}{c}{MSE}
& \multicolumn{1}{c}{Regret} & \multicolumn{1}{c}{MSE}
& \multicolumn{1}{c}{Regret} & \multicolumn{1}{c}{MSE}
& \multicolumn{1}{c}{Regret} & \multicolumn{1}{c}{MSE} \\
\midrule
SPO+ & 4.40{\color{sdgray}\,$\pm$\,1.93} & 8.58{\color{sdgray}\,$\pm$\,0.80} & 0.77{\color{sdgray}\,$\pm$\,0.09} & 146.16{\color{sdgray}\,$\pm$\,26.25} & 1.63{\color{sdgray}\,$\pm$\,0.14} & 4114{\color{sdgray}\,$\pm$\,728} & 2.08{\color{sdgray}\,$\pm$\,0.21} & 5906{\color{sdgray}\,$\pm$\,447} \\
\cellcolor{cprrow}\hspace{0.7em}\textit{+ CPR}
& \cellcolor{cprrow}4.77{\color{sdgray}\,$\pm$\,1.92} & \cellcolor{cprrow}4.36{\color{sdgray}\,$\pm$\,0.84}
& \cellcolor{cprrow}0.78{\color{sdgray}\,$\pm$\,0.09} & \cellcolor{cprrow}138.22{\color{sdgray}\,$\pm$\,24.68}
& \cellcolor{cprrow}1.63{\color{sdgray}\,$\pm$\,0.14} & \cellcolor{cprrow}757{\color{sdgray}\,$\pm$\,70}
& \cellcolor{cprrow}2.08{\color{sdgray}\,$\pm$\,0.21} & \cellcolor{cprrow}749{\color{sdgray}\,$\pm$\,70} \\
\addlinespace[2pt]
Hybrid $\gamma{=}10^{-1}$ & 5.41{\color{sdgray}\,$\pm$\,1.72} & 4.54{\color{sdgray}\,$\pm$\,0.92} & 0.98{\color{sdgray}\,$\pm$\,0.09} & 151.99{\color{sdgray}\,$\pm$\,22.65} & 1.64{\color{sdgray}\,$\pm$\,0.19} & 2005{\color{sdgray}\,$\pm$\,245} & 2.03{\color{sdgray}\,$\pm$\,0.21} & 1703{\color{sdgray}\,$\pm$\,122} \\
Hybrid $\gamma{=}10^{0}$  & 8.30{\color{sdgray}\,$\pm$\,2.20} & 4.24{\color{sdgray}\,$\pm$\,0.88} & 1.69{\color{sdgray}\,$\pm$\,0.18} & 148.79{\color{sdgray}\,$\pm$\,26.06} & 1.62{\color{sdgray}\,$\pm$\,0.16} & 1968{\color{sdgray}\,$\pm$\,260} & 2.05{\color{sdgray}\,$\pm$\,0.20} & 1771{\color{sdgray}\,$\pm$\,298} \\
Hybrid $\gamma{=}10^{1}$  & 13.38{\color{sdgray}\,$\pm$\,2.93} & 4.23{\color{sdgray}\,$\pm$\,0.90} & 2.23{\color{sdgray}\,$\pm$\,0.19} & 143.13{\color{sdgray}\,$\pm$\,16.73} & 1.80{\color{sdgray}\,$\pm$\,0.22} & 1937{\color{sdgray}\,$\pm$\,427} & 2.32{\color{sdgray}\,$\pm$\,0.19} & 1603{\color{sdgray}\,$\pm$\,97} \\
Hybrid $\gamma{=}10^{2}$  & 15.15{\color{sdgray}\,$\pm$\,3.16} & 4.23{\color{sdgray}\,$\pm$\,0.89} & 2.27{\color{sdgray}\,$\pm$\,0.20} & 139.42{\color{sdgray}\,$\pm$\,24.15} & 2.12{\color{sdgray}\,$\pm$\,0.23} & 2810{\color{sdgray}\,$\pm$\,842} & 2.61{\color{sdgray}\,$\pm$\,0.20} & 2432{\color{sdgray}\,$\pm$\,1165} \\
CAGrad & 6.63{\color{sdgray}\,$\pm$\,2.13} & 4.29{\color{sdgray}\,$\pm$\,0.85} & 1.12{\color{sdgray}\,$\pm$\,0.12} & 155.24{\color{sdgray}\,$\pm$\,28.64} & 1.65{\color{sdgray}\,$\pm$\,0.20} & 2792{\color{sdgray}\,$\pm$\,189} & 2.05{\color{sdgray}\,$\pm$\,0.16} & 2532{\color{sdgray}\,$\pm$\,91} \\
\bottomrule
\end{tabular}
\end{table*}

\subsection{Convergence and Exactness of Optimality Cuts}
\label{app:cut-convergence}

This experiment evaluates the finite convergence in Proposition~\ref{prop:constraint-generation} and the numerical equivalence of Algorithm~\ref{alg:cpr} to the full-QP formulation. Shortest path provides a direct test because its downstream problem is an LP and its optimality system is represented exactly.

At degree 8 with $1{,}000$ correction instances, the direct formulation that introduces all KKT multipliers has $57{,}240$ variables and $72{,}000$ rows. The cut formulation instead has $240$ variables and retains $84.4$ cuts on average at termination, while matching the full-QP objective within $2.2\times10^{-7}$ relative error over 5 seeds. Mean runtime falls from $71.73$ to $10.50$ seconds, a $6.76\times$ speedup.

Table~\ref{tab:cut-convergence} examines Proposition~\ref{prop:constraint-generation} as the number of correction instances varies, with cut removal disabled and separation tolerance $10^{-6}$. The Shortest Path polytope has $70$ vertices, giving the bound $70n$. In every run, the optimal value is nondecreasing, each nonterminal round adds a cut, and termination occurs with negligible violation at a small fraction of the bound. Thus, the smaller formulation preserves the CPR program in this setting.

\subsection{Sample Efficiency of Prediction Recovery}
\label{app:sample-efficiency}

We vary only the number of labeled correction instances, reusing the frozen base checkpoints. Table~\ref{tab:correction-size} reports test recovery, regret change, and agreement across all four tasks. Agreement compares optimizer outputs on the synthetic tasks and energy profiles $T^\top x\in\mathbb R^{48}$ for scheduling.

On shortest path, recovery and agreement increase with $n$, while $\Delta$Regret approaches zero. On knapsack, the cuts certify the LP relaxation, so recovery decreases as more cuts restrict the corrected head, but agreement improves and $\Delta$Regret approaches zero. This relaxation effect motivates the correction-set size used in the main experiments.

In energy-cost aware scheduling, profile agreement exceeds $0.92$ with $55$ instances, while recovery and $\Delta$Regret remain stable across $n$ on both instances. This supports test-set transfer without extending the instance-wise guarantee beyond the instances used to fit CPR.

On Energy-1 with SPO+, a disjoint correction split reduces mean MSE from $3845$ to $753$, compared with $754$ when training instances are reused. Both retain regret near $1.62\%$, so correction data need not be reused from base training.

\subsection{Recovery under Cost Noise}
\label{app:cost-noise}

Table~\ref{tab:cost-noise} perturbs the true test costs by $c_{ij}\mapsto c_{ij}\varepsilon_{ij}$ with $\varepsilon_{ij}\sim\mathcal U(1-w,1+w)$ as in Eq.~\eqref{eq:cost-generation}. All other inputs remain fixed, so the feasible region and induced decisions are unchanged and only their evaluation differs. The $w=0$ row reproduces Table~\ref{tab:indist}, serving as a consistency check.

Across the noise range, CPR retains lower MSE with nearly unchanged regret, providing empirical support under cost noise without extending the formal regret guarantee.

\subsection{Necessity of Decision-Preserving Constraints}
\label{app:unconstrained-correction}

Table~\ref{tab:unconstrained} removes the optimality constraints, leaving only the prediction objective and ridge anchor. The unconstrained fit reaches slightly lower MSE than CPR but largely abandons the base decisions, with test agreement falling to $0.400$, $0.001$, $0.029$, and $0.000$ on shortest path, knapsack, Energy-1, and Energy-2. Its mean regret rises on every task, most sharply on the synthetic benchmarks. CPR achieves nearly the same prediction improvement while retaining the base regret, isolating the role of the decision-preserving constraints.

\begin{table}[!t]
\centering
\footnotesize
\renewcommand{\arraystretch}{1.08}
\setlength{\tabcolsep}{4pt}
\caption{Regret (\%) under problem shifts, mean $\pm$ std over 5 seeds; best means are bold. The MSE reference is evaluated without correction, and each decision-focused base is followed by CPR (\colorbox{cprrow}{shaded}).}
\label{tab:problem-shift-full}
\begin{tabular}{lccc}
\toprule
\footnotesize Method & \footnotesize Shortest Path & \footnotesize Energy-1 & \footnotesize Energy-2 \\
\midrule
MSE & \textbf{13.22}{\color{sdgray}\,$\pm$\,1.61} & 2.674{\color{sdgray}\,$\pm$\,0.250} & 3.547{\color{sdgray}\,$\pm$\,0.112} \\
\addlinespace[2pt]
SPO+ & 84.33{\color{sdgray}\,$\pm$\,31.40} & 3.238{\color{sdgray}\,$\pm$\,0.234} & 5.855{\color{sdgray}\,$\pm$\,0.203} \\
\cellcolor{cprrow}\hspace{0.7em}\textit{+ CPR}
& \cellcolor{cprrow}14.02{\color{sdgray}\,$\pm$\,0.84} & \cellcolor{cprrow}1.779{\color{sdgray}\,$\pm$\,0.185} & \cellcolor{cprrow}\textbf{2.137}{\color{sdgray}\,$\pm$\,0.227} \\
PFYL & 86.54{\color{sdgray}\,$\pm$\,26.45} & 3.743{\color{sdgray}\,$\pm$\,0.902} & 7.565{\color{sdgray}\,$\pm$\,0.506} \\
\cellcolor{cprrow}\hspace{0.7em}\textit{+ CPR}
& \cellcolor{cprrow}13.94{\color{sdgray}\,$\pm$\,2.15} & \cellcolor{cprrow}1.810{\color{sdgray}\,$\pm$\,0.160} & \cellcolor{cprrow}2.358{\color{sdgray}\,$\pm$\,0.479} \\
DBB & 145.34{\color{sdgray}\,$\pm$\,34.70} & 6.655{\color{sdgray}\,$\pm$\,0.511} & 6.408{\color{sdgray}\,$\pm$\,0.552} \\
\cellcolor{cprrow}\hspace{0.7em}\textit{+ CPR}
& \cellcolor{cprrow}16.37{\color{sdgray}\,$\pm$\,1.61} & \cellcolor{cprrow}1.869{\color{sdgray}\,$\pm$\,0.164} & \cellcolor{cprrow}2.218{\color{sdgray}\,$\pm$\,0.198} \\
LAVA & 120.90{\color{sdgray}\,$\pm$\,24.69} & 4.015{\color{sdgray}\,$\pm$\,1.283} & 7.205{\color{sdgray}\,$\pm$\,2.165} \\
\cellcolor{cprrow}\hspace{0.7em}\textit{+ CPR}
& \cellcolor{cprrow}13.95{\color{sdgray}\,$\pm$\,1.55} & \cellcolor{cprrow}1.760{\color{sdgray}\,$\pm$\,0.204} & \cellcolor{cprrow}2.187{\color{sdgray}\,$\pm$\,0.214} \\
PEAR & 20.16{\color{sdgray}\,$\pm$\,10.50} & 3.195{\color{sdgray}\,$\pm$\,0.824} & 2.594{\color{sdgray}\,$\pm$\,0.493} \\
\cellcolor{cprrow}\hspace{0.7em}\textit{+ CPR}
& \cellcolor{cprrow}14.07{\color{sdgray}\,$\pm$\,1.68} & \cellcolor{cprrow}\textbf{1.744}{\color{sdgray}\,$\pm$\,0.141} & \cellcolor{cprrow}2.178{\color{sdgray}\,$\pm$\,0.221} \\
\bottomrule
\end{tabular}
\end{table}

\subsection{Regularization Sensitivity}
\label{app:regularization}
\label{app:lambda}

Table~\ref{tab:lambda} tests whether CPR is sensitive to the ridge weight $\lambda$, which anchors the corrected parameters and makes the QP solution unique. We vary it over several orders of magnitude without task-specific tuning.

Recovery is unchanged from $10^{-5}$ through $10^{-2}$ on every task. It declines at larger values on the synthetic benchmarks, whereas the energy instances vary by less than $0.08$ percentage points over the full grid. The default $\lambda=10^{-3}$ lies in the stable range and is fixed across tasks.

\subsection{Detailed Results}
\label{app:detailed-results}

Tables~\ref{tab:alternative-training} and~\ref{tab:problem-shift-full} report the complete numerical values for Figures~\ref{fig:alternatives} and~\ref{fig:shift}, respectively.

\paragraph{Alternative training objectives.}
Hybrid training is nonmonotone on energy and requires one checkpoint per $\gamma$. CPR instead retains base regret from a single checkpoint, while CAGrad does not match its error on knapsack or energy.

\paragraph{Downstream problem shifts.}
Predictors and corrections remain fixed under the problem shifts. CPR improves every base without access to the modified formulation, providing consistent empirical transfer while leaving the preservation guarantee limited to the original problems.

\subsection{\rev{Correction Runtime}}
\label{app:runtime}

\rev{With $1{,}000$ correction instances, CPR takes $7.8$ seconds on shortest path and $98$ seconds on knapsack on average over the five DFL bases, compared with $69$ and $521$ seconds for training. Knapsack runtimes range from $91$ to $104$ seconds across degrees. The $10.50$ seconds in Appendix~\ref{app:cut-convergence} refer to the separate comparison with the full QP at degree~8.}

\rev{Increasing the correction set from $100$ to $1{,}000$ instances raises runtime from $0.7$ to $7.7$ seconds on shortest path and from $29$ to $101$ seconds on knapsack. For SPO+ on shortest path, enlarging the grid from $5\times5$ to $20\times20$ increases the number of arcs from $40$ to $760$. Correction time rises from $8$ to $308$ seconds but remains below the time required to train the base predictor on the larger grid.}

\rev{With $276$ correction days, fitting takes $1.37$ seconds on Energy-1 and $2.56$ seconds on Energy-2 on average over five bases and 5 seeds. Including LP verification and binary schedule evaluation brings the totals to $10.75$ and $13.81$ seconds, most of which is spent checking the binary schedules after fitting. We report wall-clock times on the respective machines listed in Appendix~\ref{app:experiments}.}

\end{document}